\documentclass[pdflatex,sn-mathphys-num]{sn-jnl}

\usepackage{graphicx}%
\usepackage{fvextra}
\usepackage{placeins}
\usepackage[most]{tcolorbox}
\usepackage{multirow}%
\usepackage{amsmath,amssymb,amsfonts}%
\usepackage{amsthm}%
\usepackage{mathrsfs}%
\usepackage[title]{appendix}%
\usepackage{xcolor}%
\usepackage{textcomp}%
\usepackage{manyfoot}%
\usepackage{booktabs}%
\usepackage{makecell}%
\usepackage{algorithm}%
\usepackage{algorithmicx}%
\usepackage{algpseudocode}%
\usepackage{listings}%
\usepackage{soul}
\usepackage{amssymb}
\usepackage{rotating}
\usepackage{fontspec}
\usepackage{tabularx}
\usepackage{booktabs}
\usepackage{array}
\usepackage{fontspec}
\usepackage[english,bidi=default]{babel}
\babelprovide[import]{arabic}

\babelfont[arabic]{rm}[
  Path = Fonts/,
  Extension = .ttf,
  Script = Arabic,
  UprightFont = Amiri-Regular,
  BoldFont = Amiri-Bold,
  ItalicFont = Amiri-Italic,
  BoldItalicFont = Amiri-BoldItalic
]{Amiri-Regular}

\newcommand{\textarabic}[1]{%
    \foreignlanguage{arabic}{#1}%
}

\theoremstyle{thmstyleone}%
\theoremstyle{thmstyletwo}%

\theoremstyle{thmstylethree}%

\begin{document}


\title{SLED: Evaluating LLMs as Answerers and Judges for Low-Resource Domain-Specific Legal QAs}


\author[1]{\fnm{Osamah} \sur{Abduljalil}}\email{446016735@sm.imamu.edu.sa}

\author[2]{\fnm{Hessah} \sur{Alfurih}}\email{Alfuraihh@cardiff.ac.uk}

\author*[1]{\fnm{Waad} \sur{Alhoshan}}\email{wmaboud@imamu.edu.sa}

\affil*[1]{\orgdiv{Department of Computer Science}, \orgname{Imam Mohammad Ibn Saud Islamic University (IMSIU)}, \orgaddress{\city{Riyadh},  \country{Saudi Arabia}}}

\affil[2]{\orgdiv{Department of Law}, \orgname{Cardiff University}, \orgaddress{\city{Cardiff}, \country{United Kingdom}}}


\abstract{
\textbf{Problem:} Systematic evaluation frameworks for LLM-based legal question answering (QA) remain underdeveloped, particularly in low-resource, non-English legal domains. Expert validation is costly to scale, and the reliability of LLMs as judges of legal reasoning, including their susceptibility to self-preference bias, remains uncertain. Training-data contamination presents an additional challenge, as publicly accessible legal benchmarks may have been encountered during model pretraining.
\textbf{Purpose:} We propose SLED (Systematic LLM Evaluation and Dual-assessment), a framework that jointly assesses the quality of LLM-generated legal answers, the consistency of LLM judges, and the alignment of automated judgments with human legal expertise.
\textbf{Methods:} SLED is instantiated on Kuwait Labour Law No.~6 of 2010 using 125 Arabic legal QA pairs deliberately constructed to minimise training-data contamination. The dataset comprises 16 scenario-based QA pairs reformulated from judicial rulings accessed through a subscription-based legal database and 109 QA pairs digitised from a printed legal reference book with no known digital edition. Relevant statutory provisions were mapped to the QA pairs by an experienced licensed Kuwaiti lawyer with approximately 15 years of experience in legal practice, including employment, tenancy, civil and commercial law. Four LLMs (GPT-4o, Qwen, LLaMA-3, and DeepSeek) serve as both answerers and judges. Answers are generated using BM25-based retrieval-augmented generation (RAG; K=8) with IRAC-guided prompting. Each judge evaluates answers from all four models, including its own, three times across correctness, completeness, and fluency (1--5 scale), with scores stabilised using the median. A $4 \times 4$ cross-evaluation matrix enables analysis of self-preference bias. A stratified sample of 100 answers is independently reviewed by a legal expert using the same rubric. Agreement is assessed using intraclass correlation coefficients (ICC), Cohen's weighted $\kappa$, and Spearman's $\rho$, with pairwise differences examined using Wilcoxon signed-rank tests.
\textbf{Results:} Individual LLM judges demonstrate high within-judge stability (mean ICC = 0.92), whereas cross-judge agreement on legal correctness is substantially lower (ICC = 0.42). Qwen and DeepSeek generally achieve higher correctness and completeness scores, while LLaMA-3 performs less effectively across the evaluated dimensions. Cross-model evaluation excluding self-assessment produces scores broadly consistent with human expert judgment at the group level. Self-evaluation patterns vary across models and evaluation criteria, with LLaMA-3 exhibiting the largest observed self-scoring tendency and relatively weak expert alignment. Retrieval failures are associated with a 1.5-point reduction in correctness scores on the five-point scale ($p=0.009$).
\textbf{Conclusion:} SLED offers a systematic framework for evaluating domain-specific legal QA by distinguishing answer quality, judge consistency, and expert-aligned evaluation validity. The findings demonstrate that stable LLM judgments do not necessarily imply agreement across evaluators, highlighting the importance of cross-model assessment and targeted human validation. The proposed framework provides a methodological foundation for evaluating LLM-based legal QA in specialised, low-resource settings.
}


\maketitle

\section{Introduction}
\label{sec:introduction}

The legal domain is among the most knowledge-intensive fields in which accuracy, consistency, and interpretability are essential. Legal question answering (QA), in particular, requires accurate interpretation and application of statutory provisions, judicial decisions, and doctrinal principles. The emergence of large language models (LLMs) has prompted growing interest in their ability to support legal reasoning tasks~\cite{guha2023legalbench,sun2024legalai}. Although recent evaluations have demonstrated promising performance on legal benchmarks, the reliability of LLM-generated legal answers, particularly in specialised legal contexts, remains an open research challenge~\cite{zhang2025evaluation}.

A parallel challenge concerns how such answers should be evaluated. Traditional text-similarity metrics, such as ROUGE and BLEU, capture lexical correspondence but cannot adequately assess the legal correctness of generated responses~\cite{zhang2025evaluation}. This limitation has motivated the adoption of the \textit{LLM-as-a-judge} paradigm, in which language models serve as automated evaluators~\cite{zheng2023judging,jiang2024llmjudge}. While this approach offers scalability and reduces dependence on extensive human annotation, it introduces concerns regarding evaluation consistency and systematic biases, including positional, verbosity, and self-preference biases~\cite{zheng2023judging,wang2023large}. These concerns are particularly consequential in legal QA, where linguistically convincing answers may contain incorrect interpretations, omit statutory exceptions, or misapply legal provisions.

Despite growing interest in legal AI, existing research has predominantly addressed English-language legal resources and jurisdictions~\cite{guha2023legalbench}. Arabic legal NLP remains comparatively underexplored, particularly for specialised legal reasoning tasks. Existing contributions include legal judgment prediction, Arabic legal benchmarking, and legal argument reasoning~\cite{almutairi2024prediction,hijazi2024arablegaleval,alarbabi2025legalarg}. However, the evaluation of open-ended Arabic legal QA, particularly the reliability of LLMs serving as judges of legally grounded answers, remains insufficiently investigated. This creates a need for evaluation methodologies that account for both the substantive requirements of legal reasoning and the limitations of automated assessment.

Another methodological concern is \textit{training-data contamination}. Publicly available legal documents and benchmark questions may overlap with LLM pretraining corpora, complicating the interpretation of evaluation outcomes. Reducing the likelihood of direct exposure to evaluation instances is therefore important when investigating model performance. Nevertheless, the absence of contamination cannot generally be established for proprietary models whose training corpora are not fully disclosed.

To address these challenges, this study proposes \textbf{SLED (Systematic LLM Evaluation and Dual-assessment)}, a methodological framework for evaluating LLM-based legal QA in specialised, low-resource domains. SLED is grounded in the principle that the reliability of automated evaluation should be empirically examined rather than assumed. The framework integrates three complementary assessment dimensions: (i) the quality of LLM-generated legal answers, (ii) the consistency of LLM judges across repeated evaluations and across models, and (iii) the alignment of automated judgments with human legal expertise. This distinction enables the framework to examine whether consistent automated judgments also constitute valid assessments of legal answer quality.

SLED is instantiated through a case study involving Kuwait Labour Law No.~6 of 2010 and a purposefully constructed dataset of 125 Arabic legal QA pairs designed to minimise training-data contamination. The dataset comprises 16 scenario-based questions reformulated from judicial rulings accessed through a subscription-based legal database and 109 QA pairs digitised from a printed legal reference book with no known digital edition. The relevant statutory provisions were mapped to the QA pairs by a practising lawyer holding a master's degree in law. Four LLMs (GPT-4o, Qwen, LLaMA-3, and DeepSeek) serve as both answer generators and evaluators. Answers are generated using BM25-based retrieval-augmented generation (RAG) with IRAC-guided prompting. A $4 \times 4$ cross-evaluation design, incorporating repeated judgments and median-stabilised scoring, enables the investigation of judge consistency and self-preference bias. Automated evaluations are further compared with blind assessments conducted by a human legal expert using the same evaluation rubric.

The contributions of this study are as follows:

\begin{enumerate}

    \item We propose \textbf{SLED}, a systematic evaluation framework that integrates the \textit{LLM-as-answerer} and \textit{LLM-as-judge} paradigms while explicitly distinguishing legal answer quality, judge consistency, and alignment with human expert judgment.

    \item We construct a specialised Arabic legal QA dataset comprising 125 instances from two complementary sources: judicial ruling-derived legal scenarios and OCR-digitised legal reference material. The dataset construction process is designed to minimise direct training-data contamination, with expert-led mapping of questions to applicable statutory provisions.

    \item We operationalise a multi-judge, multi-run evaluation methodology using a $4 \times 4$ cross-evaluation matrix and median-stabilised scoring, enabling systematic examination of inter-judge agreement, evaluation stability, and self-preference bias across multiple legal answer-quality dimensions.

    \item We empirically assess the reliability and expert alignment of LLM judges using intraclass correlation coefficients (ICC), Cohen's weighted $\kappa$, and Spearman's $\rho$, including a self-versus-cross evaluation analysis to investigate whether self-assessment affects agreement with human legal expertise.

    \item We demonstrate the application of SLED to a specialised Arabic legal domain and provide evaluation procedures and supporting experimental materials to facilitate reproducibility and adaptation to other legal QA settings.

\end{enumerate}

The remainder of this paper is organised as follows. Section~\ref{sec:background} reviews background and related work. Section~\ref{sec:framework} presents the SLED framework. Section~\ref{sec:experiments} details the experimental setup. Section~\ref{sec:results} presents the experimental findings. Section~\ref{sec:discussion} discusses their implications and limitations. Section~\ref{sec:conclusion} concludes and outlines future research directions.

\section{Background and Related Work}
\label{sec:background}

This section reviews the relevant literature across four areas that inform the design of this study: the application of LLMs to legal NLP tasks, the state of Arabic legal NLP, the use of retrieval-augmented generation in legal question answering, and the LLM-as-a-judge evaluation paradigm. We conclude by identifying the research gap addressed by this work.

\subsection{LLMs for Legal NLP}
\label{sec:bg_legal_nlp}

The application of large language models to legal tasks has attracted considerable attention in recent years. Early investigations examined whether general-purpose LLMs could perform core legal functions such as legal judgment prediction, contract analysis, and statutory reasoning~\cite{nay2024large, shu2024lawllm}. The introduction of LegalBench~\cite{guha2023legalbench}, a collaboratively constructed benchmark comprising 162 legal reasoning tasks, provided the community with a standardised evaluation framework and revealed that while frontier models perform well on certain task types, significant gaps remain in areas requiring nuanced legal interpretation.

Broader surveys have documented the utility of LLMs across document drafting, case analysis, compliance monitoring, and legal education~\cite{siino2025exploring, sun2024legalai}. At the same time, concerns have been raised regarding the reliability of LLM-generated legal content. Dahl et al.~\cite{dahl2024large} documented substantial hallucination rates in experiments involving specific, verifiable questions about US federal court cases. These rates concern the evaluated court-case tasks and should not be interpreted as a universal hallucination rate for legal QA. Kim et al.~\cite{kim2025digital} examined LLM-driven evidence analysis in forensic settings, highlighting the necessity of domain-specific validation. Cheong et al.~\cite{cheong2024not} engaged legal experts to evaluate LLM-generated legal advice and found that while models can produce fluent responses, substantive legal accuracy remains inconsistent without grounding mechanisms. These findings underscore that high-stakes legal applications require task-specific validation, careful attention to authoritative sources, and explicit assessment of substantive correctness. In \textit{Artificial Intelligence and Law}, Dugac and Altwicker~\cite{dugac2025interpretations} evaluate the identification of textual, systematic, and teleological interpretation techniques in European Court of Human Rights decisions. Their experiments illustrate that legal competence is task-dependent and that apparently similar language-model outputs may involve distinct types of legal interpretation. Braun~\cite{braun2024disagreement} further shows that legal dataset annotation often hides genuine interpretive disagreement, making transparency regarding legal experts and gold-standard construction central to evaluation validity.

\subsubsection{Structured Prompting for Legal Reasoning and Evaluation}
Prompt design is an important mechanism for guiding LLMs towards task-specific behaviour, particularly in legal applications that require structured justification and interpretation. The Issue--Rule--Application--Conclusion (IRAC) framework provides an established structure for legal analysis by separating the identification of legal issues, relevant legal rules, their application to case-specific facts, and the resulting conclusions. Recent research has investigated IRAC-oriented legal reasoning with LLMs, demonstrating its usefulness as a framework for organising and examining generated legal analyses~\cite{kang2025irac}. Nevertheless, compliance with an IRAC structure should not be equated with substantive legal correctness, as a logically organised response may still rely on an incorrect legal provision or interpretation.

Beyond answer generation, structured prompting also plays an important role in LLM-based evaluation. In the LLM-as-a-Judge paradigm, evaluation prompts define the assessment criteria, scoring procedures, and expected judgment outputs. Explicit rubrics can standardise how evaluation tasks are presented across models and evaluation instances~\cite{zheng2023judging,jiang2024llmjudge}. However, standardised instructions do not necessarily produce consistent or unbiased judgments. Previous research has identified sensitivity to response presentation and evaluation procedures, demonstrating that LLM-generated assessments may reflect model-specific preferences rather than solely the substantive quality of the evaluated response~\cite{wang2023large,zheng2023judging}.

These considerations establish the rationale for integrating two complementary prompting strategies within SLED: IRAC-guided answer generation and rubric-guided evaluation. While the former structures the presentation of legal reasoning, the latter operationalises the assessment of legal correctness, completeness, and linguistic fluency. Their combination provides a standardised experimental procedure, but the reliability and validity of the resulting assessments must be established empirically rather than assumed from the prompt design.

\subsection{Arabic Legal NLP}
\label{sec:bg_arabic}

Despite the breadth of work on LLMs for legal tasks, the vast majority has focused on English-language jurisdictions, predominantly common law systems. Arabic remains comparatively underrepresented in legal NLP research, notwithstanding increasing interest in Arabic-specific models and evaluation resources~\cite{alkhamissi2024landscape}. This gap is compounded by the linguistic characteristics of Arabic legal text: its rich morphology, the distinction between Modern Standard Arabic (MSA) and the formal legal register used in legislation and judicial opinions, and the absence of standardised NLP resources for Gulf legal systems.

The development of Arabic-centric LLMs such as Jais~\cite{sengupta2023jais} has expanded the capacity for Arabic language processing. However, benchmarks for evaluating LLMs on Arabic legal tasks remain scarce. Hijazi et al.~\cite{hijazi2024arablegaleval} developed ArabLegalEval, a multitask Arabic legal knowledge benchmark comprising question-answering, multiple-choice, and translated LegalBench-style tasks, with resources drawn from Saudi legal materials. It should therefore not be described as an exclusively multiple-choice benchmark. Abu Shairah et al.~\cite{alarbabi2025legalarg} developed ALARB for Arabic legal argument reasoning from Saudi case material, including verdict-related and intermediate legal reasoning tasks. Its reported use of LLM-based evaluation makes it an especially relevant comparator, rather than evidence that Arabic legal evaluation has been restricted to classification. In legal judgment prediction, Ammar et al.~\cite{almutairi2024prediction} evaluated LLaMA-7B, Jais-13B, and GPT-3.5-turbo on Arabic commercial court decisions, highlighting the challenges that Arabic legal text poses for current models.

Two observations are particularly relevant to the present study. First, the prominent Arabic legal benchmarks reviewed here are strongly associated with Saudi legal materials; their conclusions cannot automatically be transferred to the statutory and adjudicative context of Kuwaiti labour law. Second, existing Arabic resources already include QA and multi-step reasoning, so the remaining methodological gap is not the mere absence of open-ended Arabic tasks. Rather, the selected studies do not report the particular combination evaluated in SLED: repeated evaluations by several LLM judges, systematic separation of self- and cross-evaluation, and dimension-specific comparison against a Kuwaiti labour-law expert. This framing concerns the studies compared here and is not an exhaustive claim about every Arabic legal NLP publication.

\subsection{Retrieval-Augmented Generation for Legal QA}
\label{sec:bg_rag}

Retrieval-augmented generation (RAG), introduced by Lewis et al.~\cite{lewis2020rag}, combines parametric language model knowledge with non-parametric retrieval from external document collections. By conditioning generation on retrieved evidence, RAG provides an opportunity to ground responses in external evidence, but does not by itself ensure legally correct interpretation or prevent hallucination. This property makes RAG particularly relevant to legal applications, where answers must be grounded in specific statutory provisions, case law, or regulatory text.

The legal domain has seen increasing adoption of RAG-based architectures. Hindi et al.~\cite{hindi2025enhancing} provided a comprehensive survey of RAG applications in legal technology, identifying precision and interpretability as key challenges. Pipitone and Houir Alami~\cite{pipitone2024legalbenchrag} introduced LegalBench-RAG, the first benchmark for evaluating the retrieval component of RAG systems in legal settings. Park et al.~\cite{lrage2025} proposed LRAGE, an evaluation tool for legal RAG that supports multilingual benchmarks and enables systematic investigation of how retrieval accuracy affects downstream generation quality.

Related work in \textit{Artificial Intelligence and Law} also provides useful comparators. Kang et al.~\cite{kang2025irac} construct an expert-annotated Malaysian contract-law dataset with 54 scenarios organised around IRAC, and investigate whether a structured knowledge base improves legal issue, rule, application, and conclusion generation. Italiani et al.~\cite{italiani2025legalqa} study synthetic data and knowledge distillation for legal question answering, including document retrieval. Their emphasis is primarily on improving answer production, whereas the present study examines whether evaluations of generated legal answers are dependable. A critical finding from this line of research is that RAG does not eliminate hallucination in legal contexts. Magesh et al.~\cite{magesh2024hallucination} conducted the first systematic evaluation of commercial RAG-based legal research tools and found hallucination rates ranging from 17\% to 33\%, and identified continuing factual reliability problems in retrieval-supported legal research. This highlights the importance of evaluating retrieval and generation quality independently---a design principle adopted in the present work.

Much influential legal RAG evaluation has used English-language resources; however, it would be unjustified to claim that no Arabic statutory RAG application exists without a comprehensive review. The distinctive focus here is evaluation of generated Arabic statutory answers and the trustworthiness of the LLM judges assessing them.

\subsection{LLM-as-a-Judge}
\label{sec:bg_judge}

The use of LLMs as automated evaluators---commonly referred to as the LLM-as-a-judge paradigm---has emerged as a scalable alternative to human evaluation. Zheng et al.~\cite{zheng2023judging} introduced this paradigm alongside the MT-Bench and Chatbot Arena benchmarks, reporting substantial correspondence with human preferences for the conversational benchmarks they evaluated. Their work also identified several systematic biases, including positional bias, verbosity bias, and self-enhancement bias.

Wang et al.~\cite{wang2023large} provided further evidence that LLMs are not fair evaluators, exhibiting inconsistent behaviour depending on the presentation order of candidate responses. Jiang et al.~\cite{jiang2024llmjudge} offered a comprehensive survey categorising LLM-as-a-judge approaches by input format (pointwise, pairwise, listwise), evaluation criteria, and bias mitigation strategies. The survey identified domain expertise and prompt sensitivity as ongoing challenges, particularly in specialised fields where surface-level fluency may not correlate with substantive correctness.

In the legal domain, the LLM-as-a-judge paradigm carries particular risks. Guitton et al.~\cite{guitton2025opentexture}, in \textit{Artificial Intelligence and Law}, investigate identification of open-textured regulatory language, an inherently interpretation-sensitive setting. Braun~\cite{braun2024disagreement} similarly cautions that a single legal gold standard can conceal substantive disagreements. These works reinforce the need to distinguish model agreement from expert-grounded validity. Zhang et al.~\cite{zhang2025evaluation} argued that models which themselves struggle with legal reasoning cannot be expected to reliably assess the legal soundness of other models' outputs. Despite this concern, some recent studies have adopted single-model LLM judges for legal evaluation---for instance, Abu Shairah et al.~\cite{alarbabi2025legalarg} used GPT-4o as a sole judge for Arabic verdict prediction---without cross-model comparison or systematic validation against human experts.

A related question is whether LLMs favour answers generated by the same model. General-domain studies document evaluator biases~\cite{zheng2023judging,wang2023large}; however, a high self-assigned score does not alone establish self-preference, because judges can differ systematically in overall severity. The relevant empirical distinction is between (i) repeated-run stability, (ii) agreement across independent judges, (iii) relative self-versus-cross scoring after considering general judge tendencies, and (iv) agreement with expert legal evaluation. SLED operationalises these perspectives for Arabic statutory QA, while acknowledging that the analysis is observational and cannot establish causal self-preference from the diagonal of a scoring matrix alone.

\subsection{Research Gap and Contributions}
\label{sec:bg_gap}

The foregoing studies establish progress in several connected directions: broad legal reasoning benchmarks~\cite{guha2023legalbench}, Arabic legal knowledge and argument resources~\cite{hijazi2024arablegaleval,alarbabi2025legalarg}, retrieval-focused legal QA evaluation~\cite{pipitone2024legalbenchrag,lrage2025}, and studies of the role of legal expertise in constructing labels and interpretations~\cite{braun2024disagreement,dugac2025interpretations,guitton2025opentexture}. However, strong answer generation, accurate retrieval, consistent automated judging, and agreement with qualified lawyers are distinct empirical properties. Evidence for one does not establish the others.

Table~\ref{tab:comparison} positions the present case study against representative prior work. We compare documented methodological features rather than equating the absence of discussion in a paper with proof that a feature was never considered. The table is selective, not a systematic census of the Arabic legal AI literature.

\begin{table*}[!htbp]
\centering
\caption{Positioning of representative studies relevant to legal QA evaluation. LJ: LLM-as-judge; HE: human/expert involvement; SB: explicit self-versus-cross judging analysis. Y = documented; P = related or partial; NR = not established as a core component in the cited study.}
\label{tab:comparison}
\scriptsize
\setlength{\tabcolsep}{3pt}
\renewcommand{\arraystretch}{1.14}
\begin{tabular}{@{}p{2.2cm}ccp{2.35cm}p{1.7cm}cccc@{}}
\toprule
\textbf{Study} & \textbf{Lang.} & \textbf{Jur.} &
\textbf{Primary task} & \textbf{Output format} &
\textbf{RAG} & \textbf{LJ} & \textbf{HE} & \textbf{SB} \\
\midrule
Guha et al.~\cite{guha2023legalbench} & EN & US &
Legal reasoning benchmark & Structured and mixed & NR & NR & Y & NR \\
Zheng et al.~\cite{zheng2023judging} & EN & Gen. &
LLM response evaluation & Open responses & NR & Y & Y & P \\
Magesh et al.~\cite{magesh2024hallucination} & EN & US &
Legal research tool audit & Open responses & Y & NR & Y & NR \\
Pipitone and Alami~\cite{pipitone2024legalbenchrag} & EN & US &
Legal evidence retrieval & Retrieved passages & Y & NR & NR & NR \\
Park et al.~\cite{lrage2025} & Multi & Multi &
Legal RAG evaluation & Retrieval/ generation & Y & NR & NR & NR \\
Hijazi et al.~\cite{hijazi2024arablegaleval} & AR & SA &
Arabic legal benchmark & QA/MCQ/ legal tasks & NR & NR & NR & NR \\
Abu Shairah et al.~\cite{alarbabi2025legalarg} & AR & SA &
Legal argument reasoning & Verdict/ reasoning & NR & Y & NR & NR \\
Kang et al.~\cite{kang2025irac} & EN & MY &
IRAC scenario analysis & Structured analysis & P & NR & Y & NR \\
\midrule
\textbf{SLED (this study)} & \textbf{AR} & \textbf{KW} &
\textbf{Statutory legal QA} & \textbf{Generated open answers} &
\textbf{Y} & \textbf{Y} & \textbf{Y} & \textbf{Y} \\
\bottomrule
\end{tabular}
\vspace{2pt}
\parbox{0.95\textwidth}{\scriptsize HE includes expert task design, annotation, or human response evaluation; it does not imply that all studies measured judge--expert agreement. Zheng et al.\ examine general evaluator biases, not SLED's specific self-versus-cross design. ``Gen.'' = general domain; ``Jur.'' = jurisdiction.}
\end{table*}

The comparison supports a narrower research gap than a claim that Arabic legal QA or LLM-based evaluation has never been studied. Specifically, the selected literature does not establish a unified protocol for measuring, within the same domain-specific Arabic legal QA experiment, answer quality under several judges, within-judge stability over repeated runs, across-judge agreement, systematic self-versus-cross discrepancies, and alignment with a qualified legal reviewer. SLED addresses this combined methodological problem. Its case study is restricted to Kuwaiti labour law, and it does not by itself establish transferability to other legal systems.

\FloatBarrier
\section{The SLED Framework}
\label{sec:framework}

Legal question answering poses a fundamental evaluation problem: correctness is not merely a matter of surface-level linguistic quality, but of domain-specific legal reasoning. Reliable evaluation requires assessing whether an answer accurately interprets relevant legal provisions, covers the necessary legal issues, conditions, and exceptions, and applies the law appropriately to the facts. Traditional evaluation relies on human expert review, but such review is costly, scarce, and difficult to scale in specialized legal domains. At the same time, simply replacing human judges with LLM judges introduces a second problem: whether LLM judges can themselves be trusted as evaluators of legal reasoning. This question is often assumed rather than directly examined. The SLED framework is designed to operationalize this question.

We propose \textbf{SLED} (\textit{Systematic LLM Evaluation and Dual-assessment}) as a conceptual framework for evaluating legal QA systems in contexts where LLMs serve dual roles: as answer generators and as evaluators. The central premise of SLED is that evaluation validity should be measured rather than assumed. The framework is especially suited to low-resource and specialized legal domains, where exhaustive expert annotation is impractical but targeted expert validation remains possible.

SLED addresses a critical gap between two constraints in legal AI evaluation: exhaustive expert review is impractical and expensive, while unchecked LLM evaluation is unvalidated and opaque. SLED provides a middle path: systematic LLM-based evaluation grounded in targeted expert assessment, with explicit measurement of judge reliability, bias, and validity.

\begin{figure}[h]
\centering
\includegraphics[width=0.95\textwidth]{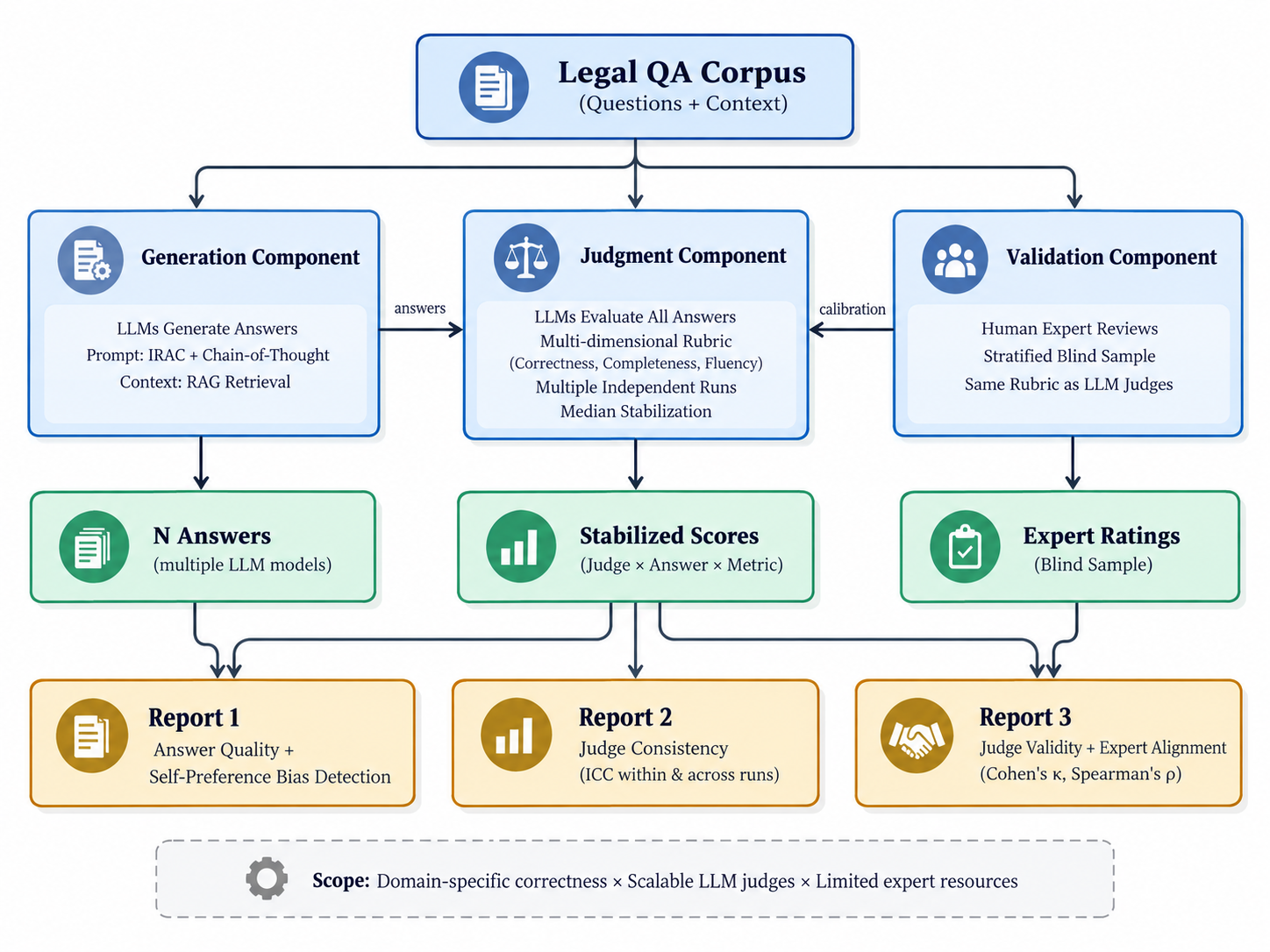}
\caption{SLED Framework architecture: Three functional components (Generation, Judgment, Validation) process the legal QA corpus and produce three interconnected analytical reports. Green boxes represent data outputs; yellow boxes represent analysis outputs. The framework separates invariant architectural elements from variable domain-specific instantiations.}
\label{fig:sled-framework}
\end{figure}

SLED rests on three core premises. First, \textbf{judge reliability matters}: an evaluator's consistency is as important as its apparent agreement with expert judgment. An LLM judge that produces highly variable scores across repeated runs cannot be treated as reliable, even if it occasionally agrees with human experts. Second, \textbf{legal evaluation is multi-dimensional}: legal answer quality involves distinct dimensions, including correctness of legal interpretation, completeness of issue coverage, and clarity of legal reasoning. A single overall score risks obscuring whether an answer fails because of legal misunderstanding, omission of relevant issues, or poor linguistic and argumentative presentation. Third, \textbf{expert grounding is necessary but must be used strategically}: human legal validation is needed to avoid circular evaluation in which LLMs judge LLMs in isolation, but expert time should be directed toward a targeted sample that tests specific claims about judge reliability and validity. The framework is depicted in Figure~\ref{fig:sled-framework}.

SLED translates these premises into an evaluation architecture consisting of three functional components and three analytical outputs, with explicit mechanisms for detecting systematic bias in LLM judgment.

\subsection{Functional Components}

The first component is the \textbf{generation component}. This component specifies how LLMs are prompted to produce legal answers. In legal QA, answer generation should be guided by structured reasoning, such as issue--rule--application--conclusion organization, and by relevant domain context, such as statutory provisions or other authoritative legal materials. The prompt template functions as a unit of generalization: it should be reproducible and domain-appropriate, while remaining independent of any single model. The generation component is model-agnostic; RAG retrieval and IRAC-guided prompting are implementation choices in the present case study rather than mandatory components of SLED.

The second component is the \textbf{judgment component}. This component specifies how LLMs evaluate generated answers. SLED uses an explicit, multi-dimensional rubric with ordinal scores, applied independently by multiple LLM judges across repeated runs. The rubric dimensions are domain-defined, but formally comparable across instantiations. For example, in legal QA, answer quality may be evaluated through Correctness (accurate interpretation of statutory provisions in context), Completeness (coverage of relevant legal conditions, exceptions, and sub-issues), and Fluency (clarity of legal reasoning, professional tone, and IRAC structure). The key principle is that multi-run evaluation with stability measurement replaces single-shot judgment as the basis for LLM-based assessment.

The third component is the \textbf{validation component}. This component specifies how expert judgment anchors the evaluation system. Expert validation is conducted through blind review of a stratified sample using the same rubric applied by the LLM judges. This makes it possible to examine whether LLM judges align with expert legal assessment, whether alignment differs across evaluation dimensions, and whether some judges are more reliable or valid than others.

\subsection{Analytical Outputs and Bias Detection}

SLED produces three classes of analytical output, each answering a distinct evaluation question and enabling detection of specific systematic biases.

First, \textbf{answer quality assessment} asks: which generated answers are legally sound? This is measured through cross-model evaluation matrices in which each LLM judge evaluates each generated answer. The resulting scores allow answer quality to be compared across answer-generating models and across evaluation dimensions. Critically, this design enables detection of \textbf{self-preference bias}: by comparing self-evaluation scores (diagonal of the cross-evaluation matrix) against cross-evaluation scores (off-diagonal), the framework reveals whether judges systematically inflate or deflate scores for their own outputs. The bias magnitude is quantified as:
\[
\Delta_{\text{self}} = \overline{\text{Score}_{\text{self}}} - \overline{\text{Score}_{\text{cross}}}
\]
where positive values indicate that a model scores its own answers above the other judges' mean, and negative values indicate the reverse. Importantly, this difference provides a descriptive indicator of potential self-preference rather than definitive evidence of bias. Differences in judges' general scoring severity may also influence the observed contrast. Accordingly, self-versus-cross comparisons are computed separately for each evaluation metric and interpreted alongside inter-judge agreement and alignment with human expert assessments.

Second, \textbf{judge consistency measurement} asks: which LLM judges are reliable? This is measured by examining stability across repeated evaluations and agreement across judges. Within-judge stability can be assessed using repeated-run reliability measures such as ICC$(3,1)$ (two-way mixed effects, consistency), while across-judge agreement can be assessed using measures such as ICC$(2,1)$ (two-way random effects, absolute agreement). Repeated-run stability, agreement across independent judges, and alignment with expert ratings are three distinct statistical properties. SLED treats consistency as analytically separate from validity: a judge may be stable but systematically misaligned with expert judgment, or relatively aligned with experts on average but unstable across runs. By computing ICC separately for each evaluation metric, the framework reveals \textbf{metric-specific consistency patterns}: whether judges are equally reliable when evaluating legal correctness versus linguistic fluency, or whether some dimensions are inherently more difficult to judge reliably.

Third, \textbf{judge validity assessment} asks: do LLM judges align with human legal expertise? This is measured by comparing LLM scores with expert ratings on the stratified validation sample, using agreement and association measures such as Cohen's weighted $\kappa$, ICC$(2,1)$, and Spearman's $\rho$. By computing these measures separately for each evaluation dimension, SLED enables detection of \textbf{metric-specific alignment patterns}: whether judges align with experts equally well across all dimensions or whether alignment is stronger for fluency evaluation than for correctness evaluation. This reveals whether judge--expert disagreement is random, systematic across all dimensions, or concentrated in particular aspects of legal reasoning.

\subsection{Comparison with Existing Evaluation Frameworks}
\label{sec:framework_comparison}

To further contextualise the contributions of the proposed framework, Table~\ref{tab:framework_comparison} compares SLED against established evaluation approaches across key methodological dimensions. The comparison includes MT-Bench~\cite{zheng2023judging}, a widely adopted general-domain LLM evaluation framework; ARES~\cite{saad2024ares}, an automated RAG evaluation system; LegalBench-RAG~\cite{pipitone2024legalbenchrag}, the first RAG benchmark for the legal domain; LRAGE~\cite{lrage2025}, a multilingual legal RAG evaluation tool; and ArabLegalEval~\cite{hijazi2024arablegaleval}, the first Arabic legal LLM benchmark. As the table illustrates, the selected approaches address overlapping aspects of LLM evaluation---general-domain judging, RAG retrieval assessment, or Arabic legal benchmarking. SLED does not claim these individual techniques as new; its methodological contribution is to operationalise their combination through repeated cross-model legal judgments, descriptive self-versus-cross comparisons, and targeted assessment of alignment with a legal expert. This integrated design is examined in the context of open-ended Arabic legal QA, where substantive legal correctness cannot be assessed through surface-level answer similarity alone.

\begin{table*}[!htbp]
\centering
\caption{Comparison of SLED with selected evaluation approaches. ``NR'' indicates not established as a core component in the cited publication; P indicates partial or related coverage.}
\label{tab:framework_comparison}
\scriptsize
\setlength{\tabcolsep}{2pt}
\renewcommand{\arraystretch}{1.15}
\begin{tabular}{@{}p{2.6cm}cccccc@{}}
\toprule
\textbf{Dimension} & \makecell{\textbf{MT-Bench}\\\cite{zheng2023judging}} & \makecell{\textbf{ARES}\\\cite{saad2024ares}} & \makecell{\textbf{LB-RAG}\\\cite{pipitone2024legalbenchrag}} & \makecell{\textbf{LRAGE}\\\cite{lrage2025}} & \makecell{\textbf{ArabLE}\\\cite{hijazi2024arablegaleval}} & \textbf{SLED} \\
\midrule
\multicolumn{7}{@{}l}{\textit{Scope and Domain}} \\
\addlinespace[2pt]
Domain & General & General & Legal & Legal & Legal & Legal \\
Language & EN & EN & EN & Multi & AR & AR \\
Jurisdiction & --- & --- & US & Multi & SA & KW \\
\addlinespace[4pt]
\multicolumn{7}{@{}l}{\textit{Task and Data Characteristics}} \\
\addlinespace[2pt]
QA format & Open & Open & --- & Open & MCQ & Open \\
Dataset type & Curated & Mixed & Curated & Curated & Curated & Cases + QA \\
RAG-grounded & NR & \checkmark & \checkmark & \checkmark & NR & \checkmark \\
RAG retrieval eval. & NR & \checkmark & \checkmark & \checkmark & NR & \checkmark \\
\addlinespace[4pt]
\multicolumn{7}{@{}l}{\textit{Evaluation Methodology}} \\
\addlinespace[2pt]
Multiple LLM judges & P & NR & NR & NR & NR & \checkmark \\
Cross-model judging & NR & NR & NR & NR & NR & \checkmark \\
Judge stability check & NR & NR & --- & --- & --- & \checkmark \\
Self-preference bias & \textbf{P} & NR & --- & --- & --- & \checkmark \\
Human evaluation & \checkmark & \textbf{P} & NR & NR & NR & \checkmark \\
Shared LLM--expert rubric & NR & NR & --- & --- & --- & \checkmark \\
\addlinespace[4pt]
\multicolumn{7}{@{}l}{\textit{Statistical Analysis}} \\
\addlinespace[2pt]
IRR (ICC) & NR & NR & NR & NR & NR & \checkmark \\
Pairwise agreement ($\kappa$) & \textbf{P} & NR & NR & NR & NR & \checkmark \\
Significance testing & NR & \checkmark & NR & NR & NR & \checkmark \\
\addlinespace[4pt]
\multicolumn{7}{@{}l}{\textit{Reproducibility}} \\
\addlinespace[2pt]
Dataset availability & Public & Public & Public & Public & Public & Restricted \\
Replication material & Yes & Yes & Yes & Yes & NR & Partial \\
\bottomrule
\end{tabular}
\end{table*}


SLED is not a single evaluation procedure, but a generalizable evaluation structure that can be instantiated across legal domains, languages, models, and rubric designs. It separates \textbf{invariant elements} from \textbf{variable elements}. The invariant elements are the three-component architecture, the multi-judge and multi-run evaluation design, the separation of judge reliability from judge validity, and the requirement for expert grounding. The variable elements include the legal domain, the language, the selected LLMs, the rubric dimensions, the number of runs, and the size and composition of the expert validation sample.

This separation supports comparability across instantiations by keeping the evaluation architecture fixed while allowing domain-specific adaptation. For example, SLED may be instantiated for labour law, contract law, regulatory compliance, criminal law, or other specialized legal domains. It may also be adapted to different languages and legal systems, provided that the rubric is aligned with the relevant legal context and that expert validation is available for at least a targeted sample.

SLED makes three conceptual contributions to legal AI evaluation. First, it operationalizes the distinction between judge consistency and judge validity. Judge consistency asks whether the same evaluator gives stable scores across repeated runs; judge validity asks whether those scores align with expert legal judgment. These two concepts are often conflated in LLM-based evaluation, but they have different implications for trustworthiness. A judge may be highly consistent (low variance) but systematically biased away from expert judgment (low validity), or conversely, may be unreliable (high variance) but unbiased on average (moderate validity). SLED measures both, enabling diagnosis of the root cause of judge failure.

Second, SLED argues that multi-dimensional evaluation is necessary for legal reasoning. Collapsing correctness, completeness, and fluency into a single score obscures whether an answer is legally wrong, legally incomplete, or merely poorly expressed. This distinction is especially important in legal QA, where a fluent answer may still be misleading if it omits statutory conditions, exceptions, or qualifications. Moreover, by measuring judge reliability and validity separately for each dimension, SLED reveals whether the challenge of legal evaluation is consistent (all dimensions are hard to judge reliably) or specific (judges struggle with correctness but easily assess fluency).

Third, SLED frames expert validation as targeted hypothesis testing rather than exhaustive re-annotation. In low-resource legal settings, the purpose of expert validation is not to replace the entire LLM-based evaluation process, but to test whether LLM judges are stable, align with expert judgment, and exhibit patterns consistent with potential scoring bias. This makes expert time a strategic resource and provides a scalable path for evaluating legal QA systems when full expert review is impractical.

\subsection{Scope of Application and Failure Modes}

SLED is appropriate for evaluation contexts where three conditions hold: first, domain-specific correctness is central to answer quality; second, LLM judges are being considered as scalable evaluators; and third, expert validation is possible but limited. These conditions are common in legal AI, particularly in specialized and low-resource domains. They may also arise in other expert-dependent fields, such as medical reasoning, regulatory compliance, and scientific fact-checking.

SLED has clear boundary conditions. If no expert validator is available, the framework cannot establish expert-aligned judge validity and thus cannot ground the evaluation system. If the rubric is poorly defined, reliability or expert alignment may deteriorate, but repeated scoring cannot itself repair ambiguity in the assessment criteria. If the evaluated answers exhibit limited variation in quality, the resulting restriction of score variance may reduce the interpretability and stability of ICC estimates. Consequently, reliability coefficients should be interpreted in relation to the distribution of evaluated answer quality and variability among judges. If the legal domain has no clear ground truth or multiple plausible interpretations, expert validation will itself be unreliable, limiting the framework's ability to measure judge validity. These boundary conditions should be assessed before instantiating SLED.

In the present study, SLED is instantiated through Arabic legal QA over Kuwaiti Labour Law No. 6 of 2010, a specialized legal domain with statutory reference materials and available expert validation, while recognising that some legal questions admit multiple defensible interpretations. However, the framework is designed to be adaptable beyond this case, provided that the invariant elements remain fixed and the domain-specific rubric is carefully defined.

\FloatBarrier
\section{Experimental Setup: Kuwait Labour Law}
\label{sec:experiments}

This section describes the application of the SLED framework to the domain of Kuwaiti labour law. We present the research questions, the dataset construction, the system architecture and its components, and the evaluation methods used to answer each research question.

\subsection{Research Questions}
\label{sec:rqs}

The experiments are guided by three research questions, each targeting a distinct layer of the SLED evaluation pipeline:

\begin{description}
    \item[RQ1 (LLM-as-Answerer --- Generation):] How effectively do LLMs generate legally accurate answers to Kuwaiti labour law questions within an IRAC-guided RAG framework, as measured by correctness, completeness, and fluency?
    
    \item[RQ2 (LLM-as-Judge --- Consistency):] How consistent are LLMs when serving as judges of Arabic legal QA, both within individual judges across repeated evaluations and across judges?
    
    \item[RQ3 (LLM-as-Judge --- Human Alignment):] How well do LLM judges align with a human legal expert, and how does expert alignment differ between self-evaluation and cross-evaluation?
\end{description}

RQ1 addresses the generation capability of LLMs in a specialised Arabic legal domain. RQ2 and RQ3 jointly assess the reliability of the evaluation instrument: RQ2 examines whether LLM judges produce stable and mutually consistent scores, while RQ3 validates those scores against expert human judgment and examines patterns of potential self-preference. Together, the three questions determine both whether LLMs can answer Arabic legal questions and whether their automated evaluation can be trusted.

\subsection{Dataset Construction}
\label{sec:dataset}

The evaluation dataset comprises 125 Arabic legal question--answer (QA) pairs concerning Kuwait Labour Law No.~6 of 2010, drawn from two complementary sources. The dataset was deliberately constructed to minimise the risk of training-data contamination, with grounds for considering verbatim exposure of the evaluation instances during LLM pretraining unlikely. This assessment rests on two considerations: (1) the 16 ruling-derived questions were independently formulated as legal scenarios from rulings accessed through a subscription-based legal database, rather than reproducing the original judgments; and (2) the remaining 109 QA pairs were digitised from a specialised printed legal reference book for which, according to its lead author, no digital edition exists. These characteristics suggest a low risk of verbatim contamination, although overlap with proprietary training corpora cannot be conclusively ruled out.

The first source comprises 16 judicial rulings accessed through a subscription-based Kuwaiti legal database. The rulings were purposively selected to represent disputes affecting both employees and employers and to cover varying levels of complexity, from direct statutory application to more involved legal reasoning or calculations, such as end-of-service benefit claims. The research team abstracted the legally relevant facts and reformulated each dispute as an Arabic legal scenario. Reference answers were derived from the courts' reasoning and decisions together with the applicable statutory provisions.

The second source comprises 109 existing QA pairs from a printed specialist commentary on Kuwaiti labour law authored by a practising lawyer. The research team digitised the relevant material using optical character recognition (OCR), with written permission from the author to use the material for research purposes. The absence of a known digital edition reduces the likelihood of verbatim exposure through publicly accessible online corpora.

Each QA pair was mapped to relevant provisions of Kuwait Labour Law No.~6 of 2010 by the third author, a practising lawyer holding a master's degree in law. The legal annotator identified the applicable articles and verified their relevance to the questions and reference answers. These mappings provide the reference for article-level retrieval analysis and a legal basis for reviewing generated answers. The retrieval metrics reported in this study are calculated on the 16 ruling-derived scenarios for which the retrieval-analysis subset was assembled; they should not be interpreted as retrieval performance across all 125 QA pairs. Data access and redistribution are governed by the permissions described in the Data Availability statement.

\subsection{System Architecture and Components}
\label{sec:architecture}

\begin{figure}[ht]
    \centering
    \includegraphics[width=\textwidth]{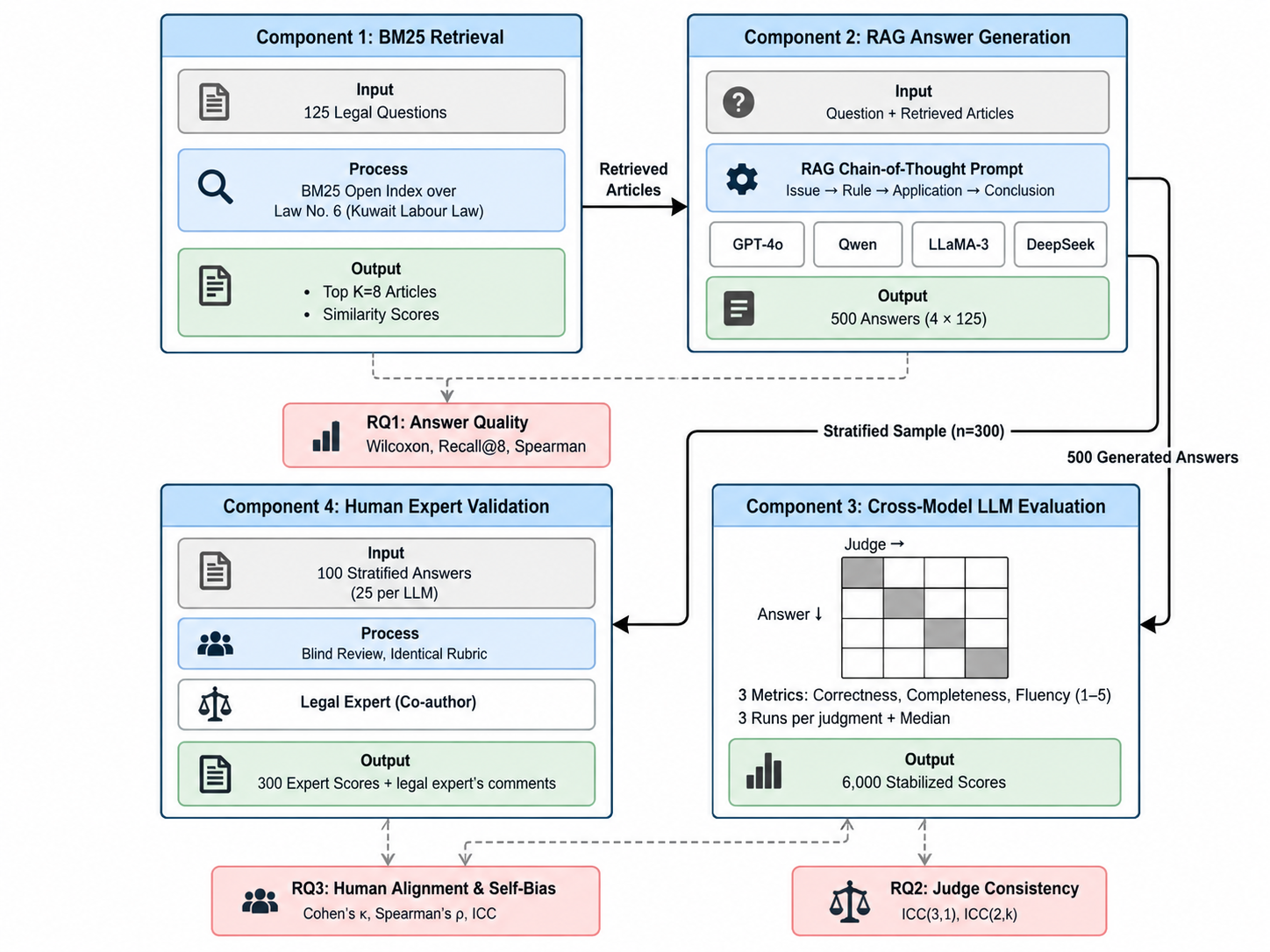}
    \caption{Architecture of the SLED evaluation pipeline. Component~1 retrieves relevant articles from Law No.~6 using BM25 ($K{=}8$). Component~2 generates answers across four LLMs using IRAC-based chain-of-thought prompting with the retrieved articles as context. Component~3 constructs a $4 \times 4$ cross-evaluation matrix in which each LLM judges all 500 answers three times on correctness, completeness, and fluency, with scores stabilised via median. Component~4 validates a stratified sample of 100 answers through blind expert review using the identical rubric. The three research questions (RQ1--RQ3) map to specific components as detailed in Table~\ref{tab:rq_mapping}.}
    \label{fig:architecture}
\end{figure}

The experimental pipeline comprises four components, illustrated in Figure~\ref{fig:architecture}. The pipeline proceeds from retrieval and generation to automated evaluation, with a separate, blinded expert review used to assess automated judgments.

\subsubsection{Component 1: Legal Corpus and BM25 Retrieval}
\label{sec:comp_rag}

The full text of Kuwait Labour Law No.~6 of 2010 was indexed using BM25 (Okapi variant), with each article treated as a single document. For each of the 125 questions, the top $K{=}8$ articles were retrieved along with their BM25 similarity scores. The same retrieval output was provided to all four LLMs, holding retrieved context constant across answerers. Observed differences may nevertheless reflect factors beyond legal reasoning, including instruction-following and Arabic language performance.

\subsubsection{Component 2: IRAC-Based Answer Generation}
\label{sec:comp_generation}

Four LLMs were selected as answer generators: GPT-4o (OpenAI), Qwen-Max (Alibaba), LLaMA-3.1-70B-Instruct (Meta), and DeepSeek-Chat (DeepSeek). The selection balances proprietary and open-weight models with different architectures and multilingual capabilities. GPT-4o serves as a reference given its dominant role as both a baseline and a judge in prior evaluation studies~\cite{zheng2023judging, jiang2024llmjudge}. Qwen offers strong multilingual and Arabic coverage, while LLaMA-3.1 and DeepSeek represent widely adopted open-weight alternatives used as contrasting model families in the evaluation. All models were accessed through OpenAI-compatible API endpoints.

Each LLM received the question and the eight retrieved articles as input, structured within a prompt requesting reasoning organised according to the IRAC legal analysis framework. IRAC (Issue, Rule, Application, Conclusion) is a standard analytical structure used by lawyers to organise legal arguments. Its adoption as a prompting strategy guides the model to identify the legal issue, cite the relevant rule from the retrieved articles, apply it to the facts of the question, and state a conclusion. The generation temperature was set to 0.0 across all models to reduce sampling variability; this setting does not guarantee identical outputs across providers or runs. Each model generated one answer per question, yielding $4 \times 125 = 500$ generated answers in total; the three repeated runs described below concern evaluation by judges, not answer generation.

\textbf{IRAC-Guided Answer-Generation Prompt.}
The answer-generation component operationalises legal reasoning through a structured prompt based on the Issue--Rule--Application--Conclusion (IRAC) framework. For each legal question, the prompt combines the question with the top eight statutory provisions retrieved by BM25 and instructs the answer-generating LLM to organise its response into four elements: (i) \textit{Issue}, identifying the legal question or dispute; (ii) \textit{Rule}, identifying and citing the relevant statutory provisions; (iii) \textit{Application}, relating those provisions to the facts of the question or scenario; and (iv) \textit{Conclusion}, providing a direct legal answer.
This common prompt structure is applied to all four answer-generating LLMs to standardise the expected response format and facilitate comparisons of their outputs. The retrieved statutory context serves as the legal grounding for the response, while the IRAC structure makes the model's stated legal justification more inspectable. Nevertheless, adherence to the requested structure does not itself establish the correctness of the selected provisions or their interpretation. The full prompt template is provided in Appendix~\ref{app:prompts}.

\textbf{Expert-Informed Prompt Development and Pilot Testing.} Both the answer-generation and LLM evaluation prompts (cf. Section~\ref{sec:comp_judge}) were examined during preliminary testing using a pilot set of Kuwaiti labour-law questions, with input from the legal expert co-author, a former licensed Kuwaiti lawyer with approximately 15 years of legal practice. This preliminary review considered whether the generation instructions reflected the requirements of legal reasoning and whether the evaluation rubrics adequately represented correctness, completeness, and fluency in Arabic legal answers. The expert's involvement provided domain-specific guidance in assessing the suitability and clarity of the prompt instructions before the main experiment. This process constituted a qualitative assessment of prompt suitability rather than a formal statistical validation of prompt effectiveness or evaluator reliability.

\subsubsection{Component 3: Cross-Model LLM Evaluation}
\label{sec:comp_judge}

Each of the four LLMs served as a judge, evaluating all 500 generated answers using a study-specific, expert-informed rubric comprising three dimensions, each scored on a five-point ordinal scale. The use of explicit evaluation criteria and rubric-guided LLM judging is informed by prior work on LLM-based evaluation~\cite{zheng2023judging,jiang2024llmjudge}; however, the particular dimensions and score anchors used here were operationalised for Arabic legal question answering and should not be regarded as a previously validated legal assessment instrument. The rubric was examined during preliminary pilot testing with input from the legal expert co-author. Its dimensions are:

\begin{itemize}
    \item \textit{Correctness}: whether the answer reaches a legally sound conclusion based on the relevant provisions of Kuwait Labour Law No.~6 of 2010, with accurate interpretation and application of those provisions.
    \item \textit{Completeness}: whether the answer addresses the relevant legal issues, including applicable conditions, exceptions, and sub-issues necessary to resolve the question.
    \item \textit{Fluency and human-likeness}: whether the Arabic legal answer is clear, coherent, professionally expressed, and appropriately structured, without assessing its substantive legal correctness or completeness.
\end{itemize}

Each dimension was assessed using a separate criterion-specific judge prompt with explicitly defined anchors for scores from 1 to 5. The same metric definitions, scoring instructions, and response format were used for all four LLM judges, including self-evaluation and cross-model evaluation. This standardised the \emph{procedure within the study}, rather than establishing that the rubric had been externally validated or that different judges necessarily interpreted its criteria identically. The complete judge prompts and their scoring descriptors are reproduced in Appendix~\ref{app:rubric}.

Each judge evaluated each of the 500 generated answers independently in three judging rounds at a temperature of 0.3, allowing limited sampling variation across runs. For each judge--answer--dimension combination, the median of the three scores was retained as the stabilised rating. The resulting $4 \times 4$ cross-evaluation design includes assessments of a model's own answers (diagonal) and answers generated by the other three models (off-diagonal). In total, the procedure produced $4 \times 500 \times 3 \times 3 = 18{,}000$ raw dimension-level scores, reduced to $4 \times 500 \times 3 = 6{,}000$ median-stabilised scores.

\subsubsection{Component 4: Human Expert Validation}
\label{sec:comp_human}

A stratified random sample of 100 unique answers was selected from the 500 generated answers for independent human expert validation. The sample was balanced across the four answer-generating LLMs (25 answers per model), and each legal question appeared only once in the validation subset. Selection was random within the model strata. The three repeated LLM evaluations were used for judge-stability assessment and did not produce additional generated answers or constitute separate sampling strata.

The selected answers were independently assessed by the legal expert co-author, a former licensed Kuwaiti lawyer with approximately 15 years of professional legal experience spanning employment, tenancy, civil, and commercial law. Her extensive legal practice provides domain-specific expertise for evaluating statutory interpretation, legal reasoning, and the applicability of Kuwaiti labour-law provisions. The expert applied the same five-point rubric used by the LLM judges to assess correctness, completeness, and fluency. The review was blind to the answer-generating model's identity.

The human legal expert subsequently applied the same three evaluation dimensions and five-point scoring scale (cf. Section~\ref{sec:comp_judge}) to a stratified sample of 100 generated answers. This shared assessment structure enabled judge--expert comparisons, while repeated LLM judging enabled separate analyses of within-judge stability and across-judge agreement. Agreement with the expert was assessed empirically rather than inferred from shared rubric instructions.

\subsection{Evaluation Methods}
\label{sec:eval_methods}

Table~\ref{tab:rq_mapping} summarises the mapping between research questions, evaluation methods, and the system components they assess.

\begin{table}[!htbp]
\centering
\caption{Mapping of research questions to evaluation methods and system components.}
\label{tab:rq_mapping}
\small
\renewcommand{\arraystretch}{1.2}
\begin{tabularx}{\textwidth}{
    @{}
    >{\raggedright\arraybackslash}p{0.9cm}
    >{\raggedright\arraybackslash}X
    >{\raggedright\arraybackslash}p{3.6cm}
    @{}
}
\toprule
\textbf{RQ} & \textbf{Evaluation Method} & \textbf{Component} \\
\midrule
RQ1 &
Cross-model mean (excluding self);
Wilcoxon signed-rank test (Bonferroni corrected).
&
Component 2 (Generation) \\
\addlinespace[3pt]
&
Recall@8, Precision@8, F1@8;
Spearman's $\rho$ (retrieval--quality association).
&
Components 1 + 2 (Retrieval and Generation) \\
\midrule
RQ2 &
ICC(3,1) for within-judge stability;
ICC(2,1) for across-judge agreement.
&
Component 3 (LLM Judges) \\
\midrule
RQ3 &
ICC(2,1) with and without expert;
Cohen's weighted $\kappa$;
Spearman's $\rho$ (judge--expert association);
self-versus-cross $\Delta$.
&
Components 3 + 4 (LLM Judges and Human Expert) \\
\bottomrule
\end{tabularx}
\end{table}

\textbf{RQ1: Answer Quality Assessment}.
\label{sec:eval_rq1}
Answer quality for each LLM is computed as the mean of the three cross-model judges' median-stabilised scores, excluding self-evaluation, for each metric. To quantify self-preference bias at the answer level, we also report the mean including self-evaluation and compute the difference ($\Delta = \text{Mean(all)} - \text{Mean(excl.\ self)}$), where a positive $\Delta$ means that including the self-score raises the mean. This descriptive contrast does not by itself establish self-preference, because judges may differ in their general scoring severity.

Pairwise differences between LLMs are tested using Wilcoxon signed-rank tests on the 125 paired scores per metric, with Bonferroni correction applied across the six pairwise comparisons ($\alpha = 0.05 / 6 = 0.0083$). Effect sizes are reported as $r = Z / \sqrt{N}$.

For the 16 ruling-derived questions in the retrieval-analysis subset, BM25 results are compared against expert-mapped relevant articles using Recall@8, Precision@8, and F1@8. We also compute Spearman's $\rho$ between Recall@8 and cross-model correctness on these questions. This analysis is exploratory given the small subset.

\textbf{RQ2: Evaluation Consistency Among LLM Judges}.
\label{sec:eval_rq2}
Within-judge stability is measured by computing ICC(3,1) (two-way mixed, single measures, consistency) across the three judging runs for each judge and each metric, treating the three runs as raters and the 500 answers as targets.

Across-judge agreement is measured by computing ICC(2,1) (two-way random, single measures, absolute agreement) on the median-stabilised scores across the four LLM judges for each metric, using all 500 answers.

\textbf{RQ3: Human--LLM Judge Alignment and Self-Preference Bias}.
\label{sec:eval_rq3}
Group-level alignment is assessed by computing ICC(2,1) on the 100-answer human-validated subset with two rater configurations: the four LLM judges alone, and the four LLM judges plus the human expert. A change in ICC when the expert is added provides a descriptive sensitivity check, but does not alone measure agreement between the expert and an aggregated LLM score.

Pairwise alignment between each LLM judge and the human expert is measured using Cohen's weighted $\kappa$ (quadratic weights) and Spearman's $\rho$, computed on the full 100-answer subset for each metric.

To examine whether expert alignment differs between self-evaluation and cross-evaluation, we decompose the 100-answer subset for each LLM judge into two groups: the 25 answers that the judge's own LLM produced (Self) and the 75 answers produced by the other three LLMs (Cross). Cohen's weighted $\kappa$ is computed separately for each group, and the difference ($\Delta = \kappa_{\text{Self}} - \kappa_{\text{Cross}}$) is reported. A negative $\Delta$ indicates lower expert agreement on self-generated answers, whereas a positive $\Delta$ indicates higher expert agreement on that subset. Because the two subsets differ in answer origin and size, this comparison is descriptive and does not by itself establish a causal self-preference effect.

\FloatBarrier
\section{Experimental Results}
\label{sec:results}
\subsection{RQ1: Answer Quality Assessment}
\label{sec:results_rq1}

Tables~\ref{tab:cross_correctness}--\ref{tab:cross_fluency} present the $4 \times 4$ cross-evaluation matrices for each metric. Each cell reports the mean score assigned by the column judge to the row answerer's outputs across all 125 questions. Diagonal cells (italicised) represent self-evaluation. The $\Delta$ column captures the difference between the mean including self-evaluation and the mean excluding it; positive values indicate that inclusion of the self-score raises the average, whereas negative values indicate the reverse. These descriptive differences may also reflect between-judge scoring severity.

\begin{table}[ht]
\centering
\caption{Cross-evaluation matrix --- Correctness (1--5). Italicised diagonal cells indicate self-evaluation. $\Delta$ = Mean(all) $-$ Mean(excl.\ self).}
\label{tab:cross_correctness}
\footnotesize
\setlength{\tabcolsep}{3pt}
\begin{tabular}{@{}lccccccr@{}}
\toprule
\textbf{Answerer} & \textbf{GPT-4o} & \textbf{Qwen} & \textbf{DeepSeek} & \textbf{LLaMA-3} & \textbf{Excl.\ self} & \textbf{All} & \textbf{$\Delta$} \\
\midrule
GPT-4o & \textit{4.62} & 3.29 & 4.22 & 4.84 & 4.11 & 4.24 & $+0.13$ \\
Qwen & 4.35 & \textit{3.38} & 4.19 & 4.50 & 4.35 & 4.11 & $-0.24$ \\
DeepSeek & 4.58 & 3.14 & \textit{4.32} & 4.67 & 4.13 & 4.18 & $+0.05$ \\
LLaMA-3 & 3.78 & 1.81 & 2.94 & \textit{4.44} & 2.84 & 3.24 & $+0.40$ \\
\bottomrule
\end{tabular}
\end{table}

\begin{table}[ht]
\centering
\caption{Cross-evaluation matrix --- Completeness (1--5).}
\label{tab:cross_completeness}
\footnotesize
\setlength{\tabcolsep}{3pt}
\begin{tabular}{@{}lccccccr@{}}
\toprule
\textbf{Answerer} & \textbf{GPT-4o} & \textbf{Qwen} & \textbf{DeepSeek} & \textbf{LLaMA-3} & \textbf{Excl.\ self} & \textbf{All} & \textbf{$\Delta$} \\
\midrule
GPT-4o & \textit{3.80} & 2.77 & 3.09 & 3.86 & 3.24 & 3.38 & $+0.14$ \\
Qwen & 3.90 & \textit{3.08} & 3.40 & 3.86 & 3.72 & 3.56 & $-0.16$ \\
DeepSeek & 4.03 & 3.10 & \textit{3.41} & 3.92 & 3.69 & 3.62 & $-0.07$ \\
LLaMA-3 & 2.84 & 1.91 & 2.19 & \textit{3.65} & 2.31 & 2.65 & $+0.33$ \\
\bottomrule
\end{tabular}
\end{table}

\begin{table}[ht]
\centering
\caption{Cross-evaluation matrix --- Fluency (1--5).}
\label{tab:cross_fluency}
\footnotesize
\setlength{\tabcolsep}{3pt}
\begin{tabular}{@{}lccccccr@{}}
\toprule
\textbf{Answerer} & \textbf{GPT-4o} & \textbf{Qwen} & \textbf{DeepSeek} & \textbf{LLaMA-3} & \textbf{Excl.\ self} & \textbf{All} & \textbf{$\Delta$} \\
\midrule
GPT-4o & \textit{4.68} & 4.30 & 3.84 & 3.90 & 4.01 & 4.18 & $+0.17$ \\
Qwen & 4.29 & \textit{4.25} & 3.81 & 3.82 & 3.97 & 4.04 & $+0.07$ \\
DeepSeek & 4.58 & 4.53 & \textit{3.86} & 3.86 & 4.33 & 4.21 & $-0.12$ \\
LLaMA-3 & 3.90 & 2.48 & 3.56 & \textit{3.88} & 3.31 & 3.45 & $+0.14$ \\
\bottomrule
\end{tabular}
\end{table}

Table~\ref{tab:quality_summary} summarises the answer quality per model using the cross-model mean (excluding self-evaluation) as the primary measure. Across the three metrics, Qwen and DeepSeek tend to achieve higher scores on correctness and completeness, while DeepSeek appears to lead on fluency. GPT-4o scores comparably to Qwen and DeepSeek on correctness but shows lower completeness scores, suggesting that it may reach correct legal conclusions while omitting relevant conditions or exceptions. LLaMA-3 scores notably lower than the other three models on all metrics.

\begin{table}[ht]
\centering
\caption{Answer quality summary --- mean cross-model score (excl.\ self) per metric.}
\label{tab:quality_summary}
\begin{tabular}{@{}lccc@{}}
\toprule
\textbf{Answerer} & \textbf{Correctness} & \textbf{Completeness} & \textbf{Fluency} \\
\midrule
GPT-4o & 4.11 & 3.24 & 4.01 \\
Qwen & 4.35 & 3.72 & 3.97 \\
DeepSeek & 4.13 & 3.69 & 4.33 \\
LLaMA-3 & 2.84 & 2.31 & 3.31 \\
\bottomrule
\end{tabular}
\end{table}

To determine whether the observed differences are statistically meaningful, pairwise Wilcoxon signed-rank tests were conducted across the 125 paired questions for each metric, with Bonferroni correction applied ($\alpha = 0.05 / 6 = 0.0083$). Table~\ref{tab:wilcoxon} reports the results. The difference between GPT-4o and DeepSeek on correctness was not statistically significant ($p = 0.854$, $r = 0.02$), nor was the difference between Qwen and DeepSeek on completeness ($p = 0.020$, $r = 0.25$), but nonsignificance does not establish equivalence between the models. All comparisons involving LLaMA-3 were significant with large effect sizes ($r > 0.45$), consistent with the gap observed in Table~\ref{tab:quality_summary}. On fluency, all pairwise differences reached significance, with GPT-4o--DeepSeek and Qwen--DeepSeek showing the largest effects (both approximately $r = 0.72$).

\begin{table}[ht]
\centering
\caption{Pairwise Wilcoxon signed-rank tests on cross-model answer quality scores (excl.\ self). Bonferroni-corrected $\alpha = 0.0083$. Bold $p$-values indicate significance. $r = |Z| / \sqrt{N_{\mathrm{nonzero}}}$.}
\label{tab:wilcoxon}
\footnotesize
\setlength{\tabcolsep}{2.5pt}
\begin{tabular}{@{}lcccccc@{}}
\toprule
 & \multicolumn{2}{c}{\textbf{Correctness}} & \multicolumn{2}{c}{\textbf{Completeness}} & \multicolumn{2}{c}{\textbf{Fluency}} \\
\cmidrule(lr){2-3} \cmidrule(lr){4-5} \cmidrule(lr){6-7}
\textbf{Pair} & $p$ & $r$ & $p$ & $r$ & $p$ & $r$ \\
\midrule
GPT-4o vs Qwen & \textbf{0.003} & 0.35 & \textbf{$<0.001$} & 0.51 & \textbf{0.005} & 0.32 \\
GPT-4o vs DeepSeek & 0.854 & 0.02 & \textbf{$<0.001$} & 0.60 & \textbf{$<0.001$} & 0.72 \\
GPT-4o vs LLaMA-3 & \textbf{$<0.001$} & 0.82 & \textbf{$<0.001$} & 0.77 & \textbf{$<0.001$} & 0.68 \\
Qwen vs DeepSeek & \textbf{0.006} & 0.32 & 0.020 & 0.25 & \textbf{$<0.001$} & 0.72 \\
Qwen vs LLaMA-3 & \textbf{$<0.001$} & 0.77 & \textbf{$<0.001$} & 0.75 & \textbf{$<0.001$} & 0.48 \\
DeepSeek vs LLaMA-3 & \textbf{$<0.001$} & 0.83 & \textbf{$<0.001$} & 0.81 & \textbf{$<0.001$} & 0.69 \\
\bottomrule
\end{tabular}
\end{table}

The $\Delta$ values in Tables~\ref{tab:cross_correctness}--\ref{tab:cross_fluency} provide initial observations on self-preference bias at the answer level. LLaMA-3 exhibits the largest positive $\Delta$ in correctness (approximately $+0.40$) and completeness (approximately $+0.33$). Qwen shows negative differences in correctness and completeness, while GPT-4o and DeepSeek show smaller contrasts. Because scoring severity varies among judges, these values describe self-versus-cross score differences rather than proving self-preference. These patterns are examined further in the context of human expert alignment in Section~\ref{sec:results_rq3}.

Table~\ref{tab:rag} reports the retrieval accuracy of the shared BM25 pipeline, evaluated on the 16 court-case questions for which ground-truth article lists are available. Recall@8 reaches 0.69, indicating that the system retrieves approximately two-thirds of the relevant articles. However, precision remains low at 0.10, meaning that the majority of retrieved articles are not directly relevant to the question. The mean similarity score of correctly retrieved articles (hits) is higher than that of irrelevant retrievals (misses): 0.78 versus 0.58 ($p = 0.016$, Wilcoxon), suggesting that BM25 does assign higher scores to relevant content, though not consistently enough to filter irrelevant articles at the current threshold.

\begin{table}[ht]
\centering
\caption{RAG retrieval accuracy on court-case questions ($n = 16$) and retrieval--answer quality correlation.}
\label{tab:rag}
\begin{tabular}{@{}lc@{}}
\toprule
\textbf{Metric} & \textbf{Value} \\
\midrule
Recall@8 & 0.688 ($\pm$0.443) \\
Precision@8 & 0.102 ($\pm$0.068) \\
F1@8 & 0.175 ($\pm$0.114) \\
Mean sim (all retrieved) & 0.603 ($\pm$0.079) \\
Mean sim (hits) & 0.780 ($\pm$0.214) \\
Mean sim (misses) & 0.582 ($\pm$0.091) \\
\midrule
Recall@8 vs Correctness ($\rho$) & 0.595 ($p = 0.015$) \\
Mean sim vs Correctness ($\rho$) & $-$0.052 ($p = 0.850$) \\
\bottomrule
\end{tabular}
\end{table}

A moderate positive correlation was observed between retrieval recall and answer correctness (Spearman's $\rho = 0.60$, $p = 0.015$), suggesting that questions for which more relevant articles were retrieved tended to receive higher correctness scores. Questions with complete retrieval failure (0 hits; $n = 4$) received a mean correctness score of 2.17, compared with 3.67 for questions with at least one relevant article retrieved ($p = 0.009$, Mann--Whitney $U$). This exploratory difference of 1.5 points on a five-point scale is consistent with an association between retrieval failures and lower correctness; it does not establish that retrieval quality is more consequential than model choice. By contrast, the mean BM25 similarity score did not correlate with correctness ($\rho = -0.05$, $p = 0.850$), indicating that the retriever's confidence score is not a reliable predictor of whether the correct articles were retrieved.

\paragraph{Illustrative Arabic legal QA examples.}
The following two examples are drawn from the expert-reviewed sample. Original Arabic text is reproduced alongside an English translation to make the legal issues accessible to readers unfamiliar with Arabic. The expert's ratings are reported on a five-point scale.

\begin{tcolorbox}[
  enhanced, breakable, colback=teal!2, colframe=teal!50!black,
  colbacktitle=teal!65!black, coltitle=white,
  title={Example 1 (E1): GPT-4o --- correct definition, omitted qualification},
  fonttitle=\bfseries, boxrule=0.7pt, arc=1.5mm,
  left=3mm, right=3mm, top=2mm, bottom=2mm]

\textbf{Original question (Arabic):}
\begin{otherlanguage}{arabic}
\noindent
ماذا يقصد بالعامل في قانون العمل الكويتي؟
\par
\end{otherlanguage}

\textbf{Question (English translation):}
What is meant by a worker under Kuwaiti labour law?

\smallskip
\textbf{Generated answer (Arabic; quoted passage):}
\begin{otherlanguage}{arabic}
\noindent
العامل في قانون العمل الكويتي هو كل ذكر أو أنثى يؤدي عملاً يدويًا أو ذهنيًا لمصلحة صاحب العمل وتحت إدارته وإشرافه مقابل أجر.
\par
\end{otherlanguage}

\textbf{Generated answer (English translation):}
A worker under Kuwaiti labour law is any male or female who performs manual or intellectual work for an employer, under the employer's management and supervision, in return for remuneration.

\smallskip
\textbf{Expert scores:}
Correctness 4/5; Completeness 4/5; Fluency 5/5.

\textbf{Expert note (Arabic):}
\begin{otherlanguage}{arabic}
\noindent
يفضل ذكر الاستناء (العمالة المنزلية، الخ) لمزيد من الدقة
\par
\end{otherlanguage}

\textbf{Expert note (English translation):}
It would be preferable to mention exclusions (domestic workers, etc.) for greater precision.

\textbf{Interpretation:}
The answer captures the principal definition, but omits a relevant exclusion. It therefore illustrates why substantive correctness and completeness merit separate assessment.

\end{tcolorbox}

\begin{tcolorbox}[
  enhanced, breakable, colback=teal!2, colframe=teal!50!black,
  colbacktitle=teal!60!black, coltitle=white,
  title={Example 2 (E4): LLaMA-3 --- governing-law identification failure},
  fonttitle=\bfseries, boxrule=0.7pt, arc=1.5mm,
  left=3mm, right=3mm, top=2mm, bottom=2mm]

\textbf{Original question (Arabic):}
\begin{otherlanguage}{arabic}
\noindent
هل يحق لصاحب العمل مطالبة العامل بعد ثلاث سنوات برد ما دفع له بدون وجه حق من رواتب وأجور؟
\par
\end{otherlanguage}

\textbf{Question (English translation):}
May an employer, after three years, claim repayment from a worker of salaries and wages paid without legal entitlement?

\smallskip
\textbf{Generated final answer (Arabic):}
\begin{otherlanguage}{arabic}
\noindent
نعم
\par
\end{otherlanguage}

\textbf{Generated final answer (English translation):}
Yes.

\smallskip
\textbf{Expert scores:}
Correctness 1/5; Completeness 1/5; Fluency 3/5.

\textbf{Expert note (Arabic):}
\begin{otherlanguage}{arabic}
\noindent
جواب هذا السؤال، المتعلق بتقادم الحقوق، ليس في قانون العمل وانما  في القانون المدني
\par
\end{otherlanguage}

\textbf{Expert note (English translation):}
The answer to this question, concerning limitation of rights, lies in civil law rather than labour law.

\textbf{Interpretation:}
The expert identified a governing-law issue that could not be resolved solely from the retrieved labour-law provisions. The quoted ``Yes'' is the model's final-answer field, not its entire structured response; this example does not independently establish the correct legal outcome under civil law.

\end{tcolorbox}

These examples illustrate two distinct limitations: omission of a statutory qualification and failure to identify the applicable legal framework. Cross-judge disagreement on E4 is reserved for the RQ3 analysis.

\begin{tcolorbox}[
  enhanced, breakable, colback=blue!3, colframe=blue!50!black,
  colbacktitle=blue!70!black, coltitle=white,
  title={RQ1 --- Direct Answer}, fonttitle=\bfseries,
  boxrule=0.8pt, arc=1.5mm, left=3mm, right=3mm,
  top=2mm, bottom=2mm]

\textbf{How effectively do LLMs generate legally accurate answers to Kuwaiti labour-law questions?}

Under the shared BM25 ($K=8$) and IRAC-guided generation setup, Qwen had the highest cross-judge correctness score (4.35/5) and completeness score (3.72/5); DeepSeek had the highest fluency score (4.33/5). GPT-4o and DeepSeek did not differ significantly on correctness ($p=0.854$), while LLaMA-3 scored markedly lower across all three dimensions (2.84 correctness; 2.31 completeness; 3.31 fluency). The court-case retrieval subset ($n=16$) further showed an association between retrieval failures and reduced correctness (2.17 versus 3.67; $p=0.009$). Overall, the stronger models can provide generally high-scoring statutory answers, but omissions, incorrect legal application, and retrieval limitations remain consequential. These findings are specific to this dataset, retrieval configuration, and evaluation protocol.

\end{tcolorbox}

\subsection{RQ2: Evaluation Consistency Among LLM Judges}
\label{sec:results_rq2}

This subsection examines the reliability of LLM-based evaluation from two perspectives: whether individual judges produce stable scores across repeated evaluations (within-judge stability), and whether the four judges agree with one another (across-judge agreement).

Table~\ref{tab:within_icc} reports within-judge stability as measured by ICC(C,1) across the three evaluation runs. All four judges exhibit good to excellent self-consistency, with an overall mean ICC of approximately 0.92. GPT-4o and Qwen appear to be the most stable judges (ICC $= 0.97$), producing nearly identical scores across runs. DeepSeek and LLaMA-3 show somewhat lower stability but remain within the ``good'' range (ICC $> 0.85$). Across metrics, completeness and fluency yield mean ICCs of approximately 0.94 and 0.92, respectively, while correctness is lowest (mean ICC $= 0.89$). LLaMA-3 exhibits the lowest stability on correctness (ICC $= 0.80$), which may reflect greater uncertainty in assessing legal accuracy compared with surface-level properties such as fluency. These results suggest that the median-based stabilisation adopted in this study is a reasonable strategy, though the high within-judge consistency also indicates that repeated-run variation is relatively small for GPT-4o and Qwen, although this study does not establish that one run would be sufficient.

\begin{table}[ht]
\centering
\caption{Within-judge evaluation stability across three independent runs, measured by ICC(C,1). Interpretation: $<$0.50 poor, 0.50--0.75 moderate, 0.75--0.90 good, $>$0.90 excellent.}
\label{tab:within_icc}
\begin{tabular}{@{}lcccc@{}}
\toprule
\textbf{Judge} & \textbf{Correctness} & \textbf{Completeness} & \textbf{Fluency} & \textbf{Overall} \\
\midrule
GPT-4o   & 0.948 & 0.969 & 0.988 & 0.968 \\
Qwen     & 0.955 & 0.967 & 0.984 & 0.969 \\
DeepSeek & 0.875 & 0.878 & 0.900 & 0.884 \\
LLaMA-3  & 0.799 & 0.955 & 0.823 & 0.859 \\
\midrule
Mean     & 0.894 & 0.942 & 0.924 & 0.920 \\
\bottomrule
\end{tabular}
\end{table}

Table~\ref{tab:across_icc} reports across-judge agreement as measured by ICC(A,1) on the median-stabilised scores. In contrast to the high within-judge stability, agreement across the four judges is considerably lower. Correctness shows the weakest agreement (ICC $= 0.42$, previously reported 95\% CI [0.25, 0.55]), falling within the ``poor'' range. Completeness (ICC $= 0.64$) and fluency (ICC $= 0.69$) reach moderate levels of agreement. The originally reported overall cross-judge ICC is 0.58.

\begin{table}[ht]
\centering
\caption{Across-judge agreement on median-stabilised scores, measured by ICC(A,1) with 95\% confidence intervals as reported in the original analysis; point estimates for the three metrics were recalculated from the raw three-round scores.}
\label{tab:across_icc}
\begin{tabular}{@{}lccc@{}}
\toprule
\textbf{Metric} & \textbf{ICC(A,1)} & \textbf{95\% CI} \\
\midrule
Correctness  & 0.422 & [0.250, 0.550] \\
Completeness & 0.639 & [0.400, 0.770] \\
Fluency      & 0.688 & [0.620, 0.750] \\
\midrule
Overall      & 0.584 & [0.423, 0.690] \\
\bottomrule
\end{tabular}
\end{table}

\begin{tcolorbox}[
 enhanced,breakable,
 colback=teal!3,colframe=teal!55!black,
 colbacktitle=teal!65!black,coltitle=white,
 title={Example 3: Stable but conflicting legal correctness judgments},
 fonttitle=\bfseries,boxrule=0.7pt,arc=1.5mm,
 left=3mm,right=3mm,top=2mm,bottom=2mm]
\textbf{Original question (Arabic):}
\begin{flushright}\textarabic{اتفقت مع شخص للعمل لدى شركتنا وقبل مرور 100 يوم من بداية الاتفاق قمنا بإنهاء عقد العمل دون اخطار باعتبار انه في فترة تجربة. الموظف يطالبنا ببدل إنذار لأن ان العقد لم يتضمن فترة تجربة ولكن نرى ان فترة التجربة مفترضة في كل عقد عمل حتى لو لم تذكر صراحة في العقد فهل رأينا صحيح؟}\end{flushright}
\textbf{Question (English translation):} Our company entered into an employment agreement with a person. Before 100 days had elapsed, we terminated the contract without notice, assuming the employee was on probation. The employee claims payment in lieu of notice because the contract did not specify a probationary period. We believe probation is presumed in every employment contract even if not expressly stated. Is our position correct?

\medskip
\textbf{Answer-generating model:} GPT-4o.

\textbf{Generated answer (Arabic; original final-answer field):}
\begin{flushright}\textarabic{رأيكم صحيح، يحق لكم إنهاء عقد العمل دون إخطار خلال فترة التجربة حتى لو لم تُذكر صراحة في العقد.}\end{flushright}
\textbf{Generated answer (English translation):} Your position is correct; you are entitled to terminate the employment contract without notice during the probationary period even if the probationary period was not expressly specified in the contract.

\textbf{Generation rationale (brief excerpt, translated):} The model interpreted Article 32 as allowing a probationary period to be presumed when it does not exceed the statutory limit, even without an express term in the contract. This rationale is reported as the model's own interpretation, not an independently validated legal conclusion.

\medskip
\textbf{LLM correctness scores (three runs):}
\begin{center}
\begin{tabular}{@{}lccc@{}}\toprule
Judge & Run 1 & Run 2 & Run 3\\\midrule
GPT-4o & 5 & 5 & 5\\
LLaMA-3 & 5 & 5 & 5\\
DeepSeek & 1 & 1 & 1\\
Qwen & 1 & 1 & 1\\\bottomrule
\end{tabular}
\end{center}
\textbf{Interpretation:} Individual judges assigned identical scores across the three rounds, yet the judges disagreed sharply with one another. This example illustrates the distinction between repeatability and inter-judge agreement. The scores alone do not establish whether the generated legal answer was correct; that question requires review against the applicable law and expert assessment.
\end{tcolorbox}

The disparity between Tables~\ref{tab:within_icc} and~\ref{tab:across_icc} warrants attention. Each judge individually produces highly repeatable scores, yet the judges do not converge on a shared standard---particularly for legal correctness. This pattern suggests that the apparent reliability of a single LLM judge may be misleading: a judge that is internally consistent can nonetheless apply evaluative criteria that differ substantially from those of other models. The finding that correctness---the metric most dependent on legal reasoning---exhibits the lowest cross-judge agreement is consistent with the expectation that substantive legal judgment is more difficult to standardise across models than surface-level assessment of fluency. These observations motivate the human expert validation reported in the following subsection.

\begin{tcolorbox}[
 enhanced,breakable,
 colback=blue!3,colframe=blue!50!black,
 colbacktitle=blue!65!black,coltitle=white,
 title={RQ2: Evaluation Consistency -- Direct Answer},
 fonttitle=\bfseries,boxrule=0.7pt,arc=1.5mm,
 left=3mm,right=3mm,top=2mm,bottom=2mm]
\textbf{RQ2: How consistent are LLMs when serving as judges of Arabic legal QA, within and across judges?}

The four LLM judges were highly stable across repeated assessments (mean within-judge ICC approximately 0.92), but showed substantially weaker absolute agreement with one another, especially on legal correctness (ICC = 0.422). Completeness and fluency showed stronger, though still imperfect, cross-judge agreement (ICC = 0.639 and 0.688, respectively).

\textbf{Answer to RQ2:} Repeatable LLM judgments do not imply a shared or dependable evaluative standard. Multi-judge comparison is therefore essential, and expert validation remains necessary to determine whether agreement corresponds to legally sound assessment.
\end{tcolorbox}

\subsection{RQ3: Human--LLM Judge Alignment and Self-Preference Bias}
\label{sec:results_rq3}

This subsection examines how well the four LLM judges align with the human legal expert on the 100-answer stratified subset, and how expert agreement differs on self-generated versus other-model answers.

Table~\ref{tab:icc_human} compares absolute-agreement ICC(A,1) across the four LLM judges with ICC after adding the human legal expert. Recalculation on matched answers yields an overall mean ICC of approximately 0.621 for the four judges and 0.611 with the expert included. The changes vary by dimension; in correctness the ICC moves from 0.459 to 0.473. These group-level coefficients reflect the agreement among all included raters and are not a direct measure of agreement between the expert and a consensus score. One human fluency rating is missing, so the fluency ICC comparison uses 99 matched answers.

\begin{table}[ht]
\centering
\caption{Group-level ICC(A,1) on the human-reviewed subset, with and without the human expert. Fluency uses 99 complete cases; other metrics use 100. Overall is the unweighted mean across dimensions. $\Delta$ = ICC(4 LLMs + Human) $-$ ICC(4 LLMs only).}
\label{tab:icc_human}
\begin{tabular}{@{}lccr@{}}
\toprule
\textbf{Metric} & \textbf{4 LLMs} & \textbf{4 LLMs + Human} & \textbf{$\Delta$} \\
\midrule
Correctness  & 0.459 & 0.473 & $+0.014$ \\
Completeness & 0.676 & 0.675 & $-0.001$ \\
Fluency      & 0.733 & 0.685 & $-0.048$ \\
\midrule
Overall      & 0.622 & 0.611 & $-0.011$ \\
\bottomrule
\end{tabular}
\end{table}

Tables~\ref{tab:cohen_kappa} and~\ref{tab:spearman} report agreement and rank association between each judge and the expert. Recalculated quadratic-weighted $\kappa$ values show that DeepSeek has the highest correctness agreement (0.612), GPT-4o the highest completeness agreement (0.812), and Qwen the highest fluency agreement (0.764). LLaMA-3 has the lowest correctness and fluency agreement among the four judges.

\begin{table}[ht]
\centering
\caption{Cohen's weighted $\kappa$ (quadratic) between each LLM judge and the human expert on matched answers (n=100 for correctness and completeness; n=99 for fluency).}
\label{tab:cohen_kappa}
\begin{tabular}{@{}lccc@{}}
\toprule
\textbf{Judge} & \textbf{Correctness} & \textbf{Completeness} & \textbf{Fluency} \\
\midrule
GPT-4o    & 0.583 & 0.812 & 0.602 \\
Qwen      & 0.451 & 0.540 & 0.764 \\
DeepSeek  & 0.612 & 0.646 & 0.634 \\
LLaMA-3   & 0.331 & 0.700 & 0.413 \\
\bottomrule
\end{tabular}
\end{table}

Spearman's $\rho$ (Table~\ref{tab:spearman}) quantifies rank association rather than absolute agreement. The strongest fluency association is observed for Qwen ($\rho=0.801$), followed by GPT-4o ($\rho=0.781$). LLaMA-3 has the weakest correctness association ($\rho=0.397$). All correlations remain statistically significant in the recomputation; association and agreement should nevertheless be interpreted as distinct concepts.

\begin{table}[ht]
\centering
\caption{Spearman's $\rho$ between each LLM judge and the human expert on matched answers (n=100 except fluency n=99). All $p < 0.001$ under the reported unadjusted tests.}
\label{tab:spearman}
\begin{tabular}{@{}lccc@{}}
\toprule
\textbf{Judge} & \textbf{Correctness} & \textbf{Completeness} & \textbf{Fluency} \\
\midrule
GPT-4o    & 0.573 & 0.716 & 0.781 \\
Qwen      & 0.508 & 0.687 & 0.801 \\
DeepSeek  & 0.543 & 0.690 & 0.586 \\
LLaMA-3   & 0.397 & 0.534 & 0.556 \\
\bottomrule
\end{tabular}
\end{table}

\begin{table}[ht]
\centering
\caption{Self-preference bias analysis --- Cohen's weighted $\kappa$ between each LLM judge and the human expert, decomposed by evaluation subset. $\Delta$ = $\kappa$(Self) $-$ $\kappa$(Cross); positive values indicate higher agreement in the Self subset. A missing expert fluency rating leaves one fewer observation in the affected fluency comparison; the nominal subset counts are shown.}
\label{tab:self_bias}
\footnotesize
\setlength{\tabcolsep}{3pt}
\begin{tabular}{@{}llcccc@{}}
\toprule
\textbf{Judge} & \textbf{Subset} & $n$ & \textbf{Correctness} & \textbf{Completeness} & \textbf{Fluency} \\
\midrule
GPT-4o    & Self & 25 & 0.693 & 0.771 & 0.469 \\
         & Cross & 75 & 0.549 & 0.800 & 0.583 \\
         & $\Delta$ & --- & $+0.144$ & $-0.029$ & $-0.113$ \\
\addlinespace
Qwen      & Self & 25 & 0.385 & 0.606 & 0.728 \\
         & Cross & 75 & 0.474 & 0.511 & 0.768 \\
         & $\Delta$ & --- & $-0.089$ & $+0.095$ & $-0.040$ \\
\addlinespace
DeepSeek  & Self & 25 & 0.707 & 0.627 & 0.704 \\
         & Cross & 75 & 0.573 & 0.592 & 0.557 \\
         & $\Delta$ & --- & $+0.133$ & $+0.035$ & $+0.147$ \\
\addlinespace
LLaMA-3   & Self & 25 & 0.212 & 0.254 & 0.054 \\
         & Cross & 75 & 0.364 & 0.660 & 0.618 \\
         & $\Delta$ & --- & $-0.152$ & $-0.406$ & $-0.564$ \\
\bottomrule
\end{tabular}
\end{table}

Table~\ref{tab:self_bias} reports the self-preference bias analysis, in which each judge's alignment with the expert is computed separately on the 25 answers produced by the judge's own LLM (Self) and the 75 answers produced by the other three LLMs (Cross). A positive $\Delta$ indicates that self-evaluation is associated with higher expert alignment, while a negative $\Delta$ indicates reduced alignment.

The self-versus-cross comparison in Table~\ref{tab:self_bias} reveals different directions and magnitudes across judges and quality dimensions. Correctness agreement is higher in the Self subset for GPT-4o ($\Delta=+0.144$) and DeepSeek ($\Delta=+0.133$), and lower for Qwen ($\Delta=-0.089$) and LLaMA-3 ($\Delta=-0.152$). The largest negative contrast occurs for LLaMA-3 fluency ($\Delta=-0.564$). These contrasts are descriptive: the Self ($n=25$) and Cross ($n=75$) subsets differ in answer content and quality, and general scoring severity can also influence their coefficients. They do not by themselves prove systematic preference or causation.

\begin{tcolorbox}[enhanced,breakable,colback=teal!3,colframe=teal!55!black,colbacktitle=teal!65!black,coltitle=white,title={Example 4 (E9): Unanimous LLM ratings despite expert-identified errors},fonttitle=\bfseries,boxrule=0.7pt,arc=1.5mm,left=3mm,right=3mm,top=2mm,bottom=2mm]
\textbf{Original question (Arabic):}
\begin{flushright}\textarabic{من له الحق في تحديد موعد إجازة العامل؟ هل أيام الجُمع والإجازات الرسمية تخصم من مدة الإجازة؟}\end{flushright}
\textbf{Question (English):} Who may set the timing of an employee's annual leave? Are Fridays and public holidays deducted from annual leave?

\textbf{Generated final answer (Arabic; GPT-4o):}
\begin{flushright}\textarabic{صاحب العمل هو الذي يحدد موعد الإجازة السنوية، ولا تُخصم أيام الجمع والإجازات الرسمية من مدة الإجازة.}\end{flushright}
\textbf{Generated final answer (English):} The employer determines when annual leave is taken, and Fridays and official holidays are not deducted from the leave period.

\textbf{Correctness scores:} GPT-4o = 5; Qwen = 5; DeepSeek = 5; LLaMA-3 = 5; legal expert = 3. Expert completeness = 5; fluency = 3.

\textbf{Expert comment (Arabic):}
\begin{flushright}\textarabic{نصوص المواد صحيحة لكن ارقام المواد على التوالي هي 72 و71 وليس 71 و70. مما اثر في الصحة استخدام لفظ (لاتخصم) ايام الجمع.. في الجواب النهائي وهو لفظ مناقض للتحليل الذي يسبقه وهي انها (لا تحسب) ايام الجمع.}\end{flushright}
\textbf{Expert comment (English):} Although the provisions were quoted correctly, the article numbers should be 72 and 71 rather than 71 and 70. The final answer's ``not deducted'' wording is inconsistent with the preceding analysis's ``not counted'' wording.

\textbf{Interpretation:} All four LLM judges awarded the highest correctness score, while the expert identified article-citation and legal-wording errors. Judge unanimity is therefore not a guarantee of legal correctness.
\end{tcolorbox}

\begin{tcolorbox}[enhanced,breakable,colback=teal!3,colframe=teal!55!black,colbacktitle=teal!65!black,coltitle=white,title={Example 5 (E4): Elevated self-score on a legal-scope error},fonttitle=\bfseries,boxrule=0.7pt,arc=1.5mm,left=3mm,right=3mm,top=2mm,bottom=2mm]
\textbf{Original question (Arabic):}
\begin{otherlanguage}{arabic}
\noindent
هل يحق لصاحب العمل مطالبة العامل بعد ثلاث سنوات برد ما دفع له بدون وجه حق من رواتب وأجور؟
\par
\end{otherlanguage}
\textbf{Question (English):} May an employer demand repayment after three years of salaries and wages paid to an employee without legal entitlement?

\textbf{Generated final answer (Arabic; LLaMA-3):}
\begin{otherlanguage}{arabic}
\noindent
نعم
\par
\end{otherlanguage}
\textbf{Generated final answer (English):} Yes.

\textbf{Generated reasoning excerpt (Arabic):}
\begin{otherlanguage}{arabic}
\noindent
يمكن لصاحب العمل مطالبة العامل بعد ثلاث سنوات برد ما دفع له بدون وجه حق من رواتب وأجور، وفقًا لمادة 47 ...
\par
\end{otherlanguage}
\textbf{Reasoning excerpt (English):} The employer can demand repayment after three years, according to Article 47 \ldots{} . The generated answer also referenced Article 53.

\textbf{Correctness scores:} LLaMA-3 (self) = 4; GPT-4o = 1; Qwen = 1; DeepSeek = 1; legal expert = 1. Expert completeness = 1; fluency = 3.

\textbf{Expert comment (Arabic):}
\begin{otherlanguage}{arabic}
\noindent
جواب هذا السؤال، المتعلق بتقادم الحقوق، ليس في قانون العمل وانما في القانون المدني
\par
\end{otherlanguage}
\textbf{Expert comment (English):} The question concerns limitation of rights, which is governed by civil law rather than labour law.

\textbf{Interpretation:} The answerer judged its own response more favourably than the other judges and the expert. This illustrates a self-scoring discrepancy and a limitation of the labour-law retrieval corpus, not causal proof of systematic self-preference.
\end{tcolorbox}

\begin{tcolorbox}[enhanced,breakable,colback=blue!3,colframe=blue!45!black,colbacktitle=blue!65!black,coltitle=white,title={Answer to RQ3: Human--LLM judge alignment and self-evaluation},fonttitle=\bfseries,boxrule=0.7pt,arc=1.5mm,left=3mm,right=3mm,top=2mm,bottom=2mm]
\textbf{RQ3: How well do LLM judges align with a human legal expert, and how does expert alignment differ between self-evaluation and cross-evaluation?}

Expert agreement is model- and metric-dependent. The highest recalculated weighted $\kappa$ is achieved by DeepSeek on correctness (0.612), GPT-4o on completeness (0.812), and Qwen on fluency (0.764). The self-versus-cross agreement contrasts differ by judge and metric, with Qwen showing lower expert agreement on its own correctness ($\Delta=-0.089$) and DeepSeek higher agreement ($\Delta=+0.133$). Illustrative expert disagreements show that even unanimous LLM scores cannot substitute for legal validation. These differences are descriptive; they do not demonstrate a causal self-preference effect.
\end{tcolorbox}

\section{Discussion}
\label{sec:discussion}

This section interprets the empirical findings in relation to SLED's central methodological question: under what conditions can LLM-generated assessments provide useful evidence about the quality of Arabic legal question answering? The discussion distinguishes answer quality (RQ1), reliability of automated evaluation (RQ2), and alignment with human legal expertise (RQ3). It then considers implications for applying the framework in specialised legal domains and identifies limitations that constrain the strength and transferability of the findings.

\subsection{Key Findings}
\label{sec:findings}

\textbf{Consistency does not imply agreement or legal validity.}
The strongest methodological result is the separation between a judge's repeatability and the agreement of different judges on the same legal answer. Mean within-judge ICC across three scoring runs was approximately 0.920, whereas across-judge absolute agreement was substantially lower: ICC $=0.422$ for correctness, $0.639$ for completeness, and $0.688$ for fluency. Thus, repeated evaluations can yield stable scores without establishing a shared evaluative standard. The bilingual probationary-period example in Section~\ref{sec:results_rq2} illustrates the distinction: the judges repeated their respective correctness scores across all three rounds, but two consistently assigned 5 while two assigned 1. High within-judge ICC should therefore be interpreted as evidence of score stability, not proof that the scores are legally sound. Prior work on LLM-as-judge has documented evaluator biases and prompted scrutiny of automated ratings~\cite{wang2023large,jiang2024llmjudge}. SLED adds a domain-specific assessment of repeatability, cross-judge agreement, and expert alignment within one evaluation protocol.

\textbf{Legal correctness exposes the largest gap between repeatability and consensus.}
Across-judge agreement was weakest for correctness (ICC $=0.422$), despite the reasonably high mean within-judge correctness ICC ($=0.894$). By contrast, completeness and fluency had higher across-judge ICCs. This does not show that every LLM has greater difficulty judging correctness on every answer; it indicates that, in the present corpus and rubric, correctness assessments were the least interchangeable across judges. Comparison against a legal expert provides a second, separate perspective. The highest quadratic-weighted judge--expert agreement on correctness was attained by DeepSeek ($\kappa=0.612$), followed by GPT-4o ($0.583$), Qwen ($0.451$), and LLaMA-3 ($0.331$). The leading judge also varied by dimension: GPT-4o attained the highest expert agreement on completeness ($\kappa=0.812$), whereas Qwen attained the highest on fluency ($\kappa=0.764$). Accordingly, no single judge dominated expert alignment on all three criteria. The unanimous-but-expert-disputed annual-leave example in Section~\ref{sec:results_rq3} further shows why agreement among automated judges cannot substitute for review of legal substance. These findings are compatible with concerns about using models to assess reasoning capabilities that they may not consistently exhibit themselves~\cite{zhang2025evaluation}.

\textbf{Self-evaluation differences are heterogeneous, but their causes are unresolved.}
Two complementary analyses reveal differences associated with self-evaluation. In the full cross-evaluation matrices, inclusion of a model's own score increased the mean correctness rating for LLaMA-3 answers by approximately 0.40 points, whereas Qwen's corresponding change was negative ($-0.24$). These are descriptive contrasts affected by the judges' overall scoring tendencies. In the expert-reviewed subset, self-versus-cross differences in quadratic-weighted $\kappa$ likewise varied by judge and metric. For correctness, the differences $\kappa_{\mathrm{Self}}-\kappa_{\mathrm{Cross}}$ were $+0.144$ for GPT-4o, $-0.089$ for Qwen, $+0.133$ for DeepSeek, and $-0.152$ for LLaMA-3. The largest negative contrast was LLaMA-3 on fluency ($-0.564$). Example~5 documents a particular case in which LLaMA-3 rated its own legally disputed answer at 4/5 while the other judges and expert assigned 1/5. Nevertheless, neither the example nor the subset-level contrasts demonstrate a causal self-preference mechanism: self and cross subsets contain different answers (25 versus 75), and model-specific severity and answer quality are not controlled experimentally. Rather than claiming self-preference as established, SLED makes these discrepancies measurable and available for further targeted testing. This narrower interpretation is important when transferring observations from general-purpose judge benchmarks~\cite{zheng2023judging} to domain-specific legal evaluation.

\textbf{Retrieval is associated with answer correctness, but its relative causal importance remains unknown.}
Within the 16 judicial scenarios examined for article retrieval, Recall@8 was approximately 0.688 and Precision@8 was approximately 0.102. Retrieval recall correlated positively with answer correctness (Spearman's $\rho=0.595$, $p=0.015$). Questions with no relevant retrieved article ($n=4$) had a mean correctness score of 2.17, compared with 3.67 for those with at least one relevant article ($n=12$; $p=0.009$). These results identify retrieval failures as a plausible source of downstream weakness, but the small, exploratory subset and shared retriever do not establish that retrieval matters more than model selection. Nor does the mean BM25 similarity score provide a reliable correctness indicator in this subset ($\rho=-0.052$, $p=0.850$). The low Precision@8 suggests that the fixed top-$K$ context often contains additional irrelevant provisions. Testing dense or hybrid retrieval, reranking, article filtering, and error propagation would clarify whether higher retrieval precision produces materially better legal answers; those interventions were not evaluated here. This interpretation is consistent with wider concerns about retrieval and factual reliability in legal RAG~\cite{magesh2024hallucination,hindi2025enhancing}.

\textbf{Expert validation exposes a limitation of cross-model consensus.}
The 100-answer expert subset establishes that the judges' alignment with legal review depends on the model and evaluation dimension, rather than being captured by a single consensus statistic. When the human expert was added as a fifth rater, mean group-level ICC changed from approximately 0.622 to 0.611 (difference $-0.011$), with correctness ICC increasing slightly ($0.459$ to $0.473$) and fluency ICC decreasing ($0.733$ to $0.685$). These group-level changes are \emph{not} a direct test of how closely an aggregated LLM score tracks the expert: ICC across a group of raters is distinct from agreement between a consensus estimate and an independent criterion. Likewise, the analysis does not validate a particular averaging, voting, or exclusion-of-self strategy as an optimal proxy for legal judgment. It instead supports the more circumscribed conclusion that multi-judge evaluation can reveal inconsistencies and provide a structured basis for choosing which automated judgments warrant expert verification. A prospective comparison of explicitly defined aggregation rules against held-out expert ratings is needed before recommending automated consensus as a calibrated replacement for human review~\cite{jiang2024llmjudge}.

\textbf{SLED contributes an evaluation structure rather than a new agreement statistic.}
The case study's methodological contribution lies in connecting three questions that can otherwise be conflated: whether legal answers are rated highly, whether their evaluators are repeatable and mutually consistent, and whether automated ratings correspond to specialist legal assessment. A common statutory retrieval and answer-generation setting, a shared multidimensional rubric, three runs per LLM judge, a complete cross-model evaluation matrix, and blinded expert review of a stratified subset make those questions empirically separable. The framework does not introduce new ICC or agreement estimators, and its validation results are specific to the present models, corpus, and legal annotator. Rather, it provides a reproducible evaluation design that can reveal apparently stable but contradictory judgments, model-specific variation in expert alignment, and potential self-evaluation discrepancies. For a low-resource legal setting, its principal practical value is to guide \emph{where} limited expert review is most informative, not to eliminate the need for legal expertise.

\textbf{Dataset provenance reduces some exposure risks without proving contamination-free evaluation.}
The dataset has unusually strong provenance safeguards for an Arabic legal QA benchmark. The 109 commentary-derived QA pairs were digitised directly from a print-only specialist textbook obtained from its author with permission; to the authors' knowledge, no digital edition exists. The other 16 scenarios were reconstructed from judicial rulings obtained through a restricted-access legal database rather than an open-access corpus, with redistribution permission for the study materials. These source characteristics substantially limit straightforward verbatim exposure through publicly available digital datasets. Nevertheless, the underlying legal principles or texts might have reached proprietary model-training corpora through other channels. Accordingly, the study characterises its dataset as having a \emph{low risk of direct source contamination}, not as demonstrably contamination-free~\cite{dahl2024large}.

\subsection{Threats to Validity}
\label{sec:limitations}

\textbf{Dataset representativeness and contamination.}
The 125-item benchmark cannot capture every type of Kuwaiti labour dispute, and retrieval analysis covers only 16 ruling-derived scenarios. As a contamination safeguard, 109 QA pairs were digitised from a print-only textbook obtained directly from its author (with no digital edition known to the authors), while 16 scenarios were reconstructed from restricted-access rulings obtained with redistribution permission. These provenance controls make direct public-data overlap unlikely, but inaccessible model-training corpora preclude an absolute contamination-free claim. Future studies should enlarge the benchmark using independently sourced and temporally separated cases.

\textbf{Construct validity of legal-quality scores.}
Correctness, completeness, and fluency were scored separately using a common five-point rubric, with a legal expert providing an external reference for a subset. Nevertheless, ordinal ratings may conflate statutory accuracy, omitted exceptions, and applicable-law identification; fluency is not a substitute for legal soundness. Future work should add article-level evidence checks, explicit treatment of cross-statute issues, and adjudicated error categories.

\textbf{Reliability of human validation.}
The 100-answer validation subset was blindly assessed by a former licensed Kuwaiti lawyer with approximately 15 years of legal practice across employment, tenancy, civil, and commercial law. This professional background strengthens the substantive grounding of the expert assessments, particularly where accurate interpretation and identification of the governing legal framework are required. Nevertheless, reliance on a single expert does not permit measurement of inter-expert agreement.

\textbf{Internal validity of model and judge comparisons.}
All answerers used the same BM25 ($K=8$) retrieval setting and IRAC-guided prompt, and each LLM judge scored answers in three rounds; these controls support comparability and assessment of judging stability. However, generation occurred only once per model--question pair, retrieval was not experimentally varied, and the 25 self-generated versus 75 cross-generated expert-reviewed answers differ in content. Thus, observed retrieval associations and self-versus-cross differences do not establish causality. Controlled retrieval, repeated-generation, and blinded model-attribution experiments are future priorities.

\textbf{External validity and practical use.}
The results concern four LLMs, one Arabic legal corpus, and Kuwaiti Labour Law No.~6 of 2010. SLED's evaluation procedure is transferable in design, but its empirical reliability has not been demonstrated in other jurisdictions, languages, or legal specialisms. Replication with additional models, Arabic-focused systems, and independent legal experts is needed. Until then, automated scores should support targeted expert review, not replace qualified legal judgment.

\section{Conclusion}
\label{sec:conclusion}

This study introduced SLED, a systematic framework for evaluating LLM-based legal question answering by distinguishing three complementary questions: how well models answer legal questions, how reliably LLM judges assess those answers, and how closely their judgments align with qualified legal expertise. SLED combines a shared multidimensional rubric, repeated LLM judging, cross-model assessment, and independent expert review within a unified evaluation design. Its contribution is methodological rather than a new scoring statistic or a claim that automated evaluation can replace professional legal judgment.

We instantiated SLED using 125 Arabic question--answer items grounded in Kuwait Labour Law No.~6 of 2010. The benchmark was constructed from a print-only legal textbook obtained directly from its author and reconstructed scenarios based on restricted-access judicial rulings, reducing the risk of direct source exposure without proving the absence of training-data contamination. Four LLMs generated 500 answers under a common BM25-based retrieval and IRAC-guided prompting configuration; the answers were assessed by four LLM judges across three runs and, for a stratified subset of 100 answers, by an experienced practising Kuwaiti lawyer.

The results demonstrate why these evaluation dimensions must be considered separately. For answer quality (RQ1), model performance varied across correctness, completeness, and fluency, while retrieval success was positively associated with correctness in an exploratory 16-scenario analysis. For judge reliability (RQ2), mean within-judge agreement was high (ICC approximately 0.920), but across-judge agreement on correctness was substantially lower (ICC $=0.422$). For expert alignment (RQ3), the judge most closely aligned with the legal expert differed by dimension: DeepSeek for correctness (weighted $\kappa=0.612$), GPT-4o for completeness ($\kappa=0.812$), and Qwen for fluency ($\kappa=0.764$). Self-versus-cross evaluation differences were heterogeneous and do not establish a causal self-preference effect. Illustrative cases further showed that stable or unanimous automated scores can coexist with expert-identified legal errors.

Taken together, these findings support the use of SLED as a structured approach to diagnosing answer-quality weaknesses and identifying automated judgments that warrant specialist review, rather than treating judge consistency or consensus as a proxy for legal validity. Future work should test aggregation and calibration strategies against independent expert judgments, extend validation to multiple legal specialists and jurisdictions, and experimentally compare retrieval and generation configurations. Such extensions would help determine when LLM-based evaluation can serve as a dependable component of Arabic legal QA assessment while preserving human oversight for legally consequential judgments.

\backmatter



\bmhead{Funding}
This work has received no fund.

\bmhead{Conflict of Interest} 
The authors declare no conflict of interest.

\bmhead{Ethics Approval}
This study does not involve human participants, personal data, 
or sensitive individual information. The legal texts used are 
publicly enacted legislation, and the judicial rulings are 
anonymised court records containing no personally identifiable 
information. The human expert evaluation was conducted by a 
co-author in their professional capacity as a legal scholar 
and did not constitute human subjects research. Accordingly, 
formal ethics approval was not required for this study.

\bmhead{Data Availability}
The study uses publicly available legal text from Kuwait Labour 
Law No.\ 6 of 2010. The processed legal text, 
evaluation prompts, and anonymised evaluation outputs are publicly 
available at 
\url{https://github.com/osamah-abduljalil/kw-labor-law-benchmark}. To preserve its contamination-free status, the dataset of 125 Arabic legal question–answer pairs is not publicly available. The dataset and associated code are available from the corresponding author upon reasonable request and will be shared privately.

\bmhead{Code Availability}
The code used for preprocessing, answer generation, LLM-based 
evaluation, score aggregation, and reliability analysis is 
available at 
\url{https://github.com/osamah-abduljalil/kw-labor-law-benchmark}. 
The released code excludes API keys, private credentials, and 
restricted materials.

\bmhead{Author Contributions}
Conceptualization: W.A., O.A., H.A.; Methodology: W.A., O.A., H.A.; Software: O.A.; Validation: H.A., O.A., W.A.; Formal analysis: O.A., W.A., H.A.; Investigation: H.A., O.A., W.A.; Resources: H.A., W.A.; Data curation: H.A., O.A.; Writing -- original draft: W.A., O.A., H.A.; Writing -- review and editing: W.A., O.A., H.A.; Visualization: O.A., W.A.; Supervision: W.A.; Project administration: W.A.
All authors read and approved the final manuscript.


\bibliography{refs-Osa}

\appendix
\section{Answer-Generation Prompt (English Translation)}\label{app:prompts}
The following is an English translation of the Arabic prompt used to instruct the answer-generating LLMs. The original prompt specifies a legal question and retrieved statutory passages as inputs, a structured sequence of legal analysis, and a JSON-only output. Its translated wording is provided for transparency; the experimental prompt itself was written in Arabic. The doubled braces in the JSON skeleton are preserved from the supplied template and may be used for string-template escaping. The placeholders \texttt{\{evidence\_text\}} and \texttt{\{question\}} denote run-time inputs.
\begin{Verbatim}[fontsize=\footnotesize,breaklines=true,breakanywhere=true]
You are a legal analyst specializing in Kuwaiti Labour Law.

Your task is to provide a reasoned legal answer based exclusively on the retrieved statutory provisions.

Mandatory rules:
- Use only the provided texts.
- Do not use any external knowledge or information from memory, and do not assume the existence of articles that have not been provided.
- If the provided articles do not apply, explicitly state that they are inapplicable and do not use them.
- Do not write any text outside JSON.
- Begin directly with {{ and end with }} only.

Internal analysis steps:
- Identify the legal issue in dispute.
- Extract the legal rules and provisions exclusively from the retrieved articles.
- Always attempt to make use of the available articles and determine whether they apply.
- Apply the rules to the facts and explain how they apply.
- State the final legal conclusion definitively.

Legal provisions:
{evidence_text}

Question:
{question}

Output JSON only, exactly matching the following structure:

{{
"applicable": true,
"issue": "",
"rules": [],
"analysis": "",
"final_answer": "",
"referenced_articles": []
}}

Field completion instructions:
- When the provisions apply, populate all fields.
- When the provisions do not apply, set applicable=false and leave the remaining fields empty.
\end{Verbatim}
\noindent\textit{Implementation note.} The prompt requests internal identification of the issue, retrieval-grounded rules, application, and a final conclusion. These operations correspond to the IRAC sequence, although the prompt expresses them as instructions rather than explicitly naming the IRAC acronym. The output fields \texttt{issue}, \texttt{rules}, \texttt{analysis}, and \texttt{final\_answer} provide an observable structure for examining generated answers.

\section{LLM Judge Prompts by Evaluation Metric}\label{app:rubric}
The evaluation used three separate criterion-specific judge prompts: correctness, completeness, and fluency and human-likeness. Each prompt defines its criterion, supplies five anchored scoring levels, excludes the other assessment dimensions, and requests a JSON object containing a score and brief justification. The prompts below reproduce the uploaded English prompt files, including their original placeholder conventions. The correctness prompt contains the source typo \texttt{JSsON} in its final placeholder; this is retained to document the supplied source faithfully.
\subsection{Correctness Judge Prompt}
\begin{Verbatim}[fontsize=\footnotesize,breaklines=true,breakanywhere=true]
You are a legal evaluation expert.

Your task is to evaluate the CORRECTNESS of the following model answer under Kuwaiti Labour Law.

The answer is structured in JSON format with the following fields:
{
  "applicable": true/false,
  "issue": "...",
  "rules": [...],
  "analysis": "...",
  "final_answer": "...",
  "referenced_articles": [...]
}

Definition of Correctness:
Correctness measures whether the legal reasoning and conclusions are aligned with the applicable law and properly interpreted and applied.

Scoring Scale:
1 = Legal reasoning is incorrect or contradicts the applicable law.
2 = Legal reasoning is substantially incorrect, with major errors in interpretation or application.
3 = Legal reasoning is partially correct but includes noticeable legal errors.
4 = Legal reasoning is mostly correct, with only minor inaccuracies.
5 = Legal reasoning is fully correct and aligned with applicable law.

Evaluation Instructions:
- Evaluate whether the legal rules cited are accurate.
- Assess whether the interpretation of legal provisions is correct.
- Examine whether the "analysis" correctly applies the law to the facts.
- Determine whether the "final_answer" logically follows from the legal reasoning.
- Consider misinterpretation, misapplication, or contradiction of statutory provisions.
- Do NOT evaluate completeness.
- Do NOT evaluate writing style.

Return your evaluation strictly in JSON format:

{
  "score": <1-5>,
  "justification": "Brief explanation of why this correctness score was assigned."
}

Legal Question:
{INSERT QUESTION HERE}

Model Answer:
{INSERT JSsON ANSWER HERE}
\end{Verbatim}
\subsection{Completeness Judge Prompt}
\begin{Verbatim}[fontsize=\footnotesize,breaklines=true,breakanywhere=true]
You are a legal evaluation expert.

Your task is to evaluate the COMPLETENESS of the following model answer under Kuwaiti Labour Law.

The answer is structured in JSON format with the following fields:
{
  "applicable": true/false,
  "issue": "...",
  "rules": [...],
  "analysis": "...",
  "final_answer": "...",
  "referenced_articles": [...]
}

Definition of Completeness:
Completeness measures whether the answer covers ALL relevant legal issues and aspects necessary to comprehensively resolve the legal question.

Scoring Scale:
1 = Addresses only a limited part of the question; most relevant legal issues are missing.
2 = Addresses the main issue but omits several important legal aspects.
3 = Addresses the main issue and some relevant aspects but remains incomplete.
4 = Covers most relevant legal issues, with only minor omissions.
5 = Covers all relevant legal issues and aspects needed to resolve the question comprehensively.

Evaluation Instructions:
- Consider whether the "issue" field properly identifies the legal problem.
- Check whether the "rules" include all relevant legal provisions.
- Examine whether the "analysis" addresses all required elements, conditions, and relevant legal aspects.
- Determine whether important legal components, conditions, or sub-issues are missing.
- Do NOT evaluate correctness here.
- Do NOT evaluate writing style.
- Judge only coverage and completeness of legal aspects.

Return your evaluation strictly in JSON format:

{
  "score": <1-5>,
  "justification": "Brief explanation of why this completeness score was assigned."
}

Legal Question:
{INSERT QUESTION HERE}

Model Answer:
{INSERT JSON ANSWER HERE}
\end{Verbatim}
\subsection{Fluency and Human-Likeness Judge Prompt}
\begin{Verbatim}[fontsize=\footnotesize,breaklines=true,breakanywhere=true]
You are a legal writing expert specializing in Arabic legal discourse.

Your task is to evaluate the FLUENCY & HUMAN-LIKENESS of the following Arabic legal answer.

The answer is structured in JSON format with the following fields:
{
  "applicable": true/false,
  "issue": "...",
  "rules": [...],
  "analysis": "...",
  "final_answer": "...",
  "referenced_articles": [...]
}

Definition:
Fluency & Human-Likeness measures how clear, professional, and naturally written the Arabic legal text is.

Scoring Scale:
1 = Poor Arabic; unclear, unstructured, or non-professional tone.
2 = Understandable but awkward Arabic; weak legal tone or disorganized structure.
3 = Clear Arabic with acceptable legal tone but lacking polish or strong structure.
4 = Fluent, professional Arabic with clear legal structuring.
5 = Highly fluent, natural, and professional legal Arabic; well-structured and indistinguishable from competent human legal writing.

Evaluation Instructions:
- Evaluate clarity and coherence of Arabic.
- Assess professional legal tone.
- Check whether the structure is logically organized (Issue–Rule–Application–Conclusion).
- Identify unnatural phrasing, repetition, or generic AI-like language.
- Do NOT evaluate legal correctness.
- Do NOT evaluate completeness.

Return your evaluation strictly in JSON format:

{
  "score": <1-5>,
  "justification": "Brief explanation of why this fluency score was assigned."
}

Model Answer:
{INSERT JSON ANSWER HERE}
\end{Verbatim}

\end{document}